\documentclass[journal]{IEEEtran}

\usepackage{graphicx}
\graphicspath{{figures/}}
\usepackage{amsmath,amssymb,amsfonts}
\usepackage{bm}

\usepackage{amsthm}
\usepackage[table]{xcolor}
\usepackage{booktabs}
\usepackage{multirow}
\usepackage{array,tabularx}
\usepackage[caption=false,font=footnotesize]{subfig} 
\usepackage{url}
\usepackage{algorithm}
\usepackage{algpseudocode}
\usepackage{cite}
\usepackage{tikz}

\usetikzlibrary{arrows.meta,positioning,fit,backgrounds,shapes.misc,calc,shadows}
\usepackage[hidelinks]{hyperref} 
\usepackage{orcidlink}
\hypersetup{pdftitle={Mission-Aware Runtime Coordination over Task Graphs for Multi-Robot Systems},
            pdfauthor={}, pdfsubject={}, pdfkeywords={}, pdfcreator={}}
\definecolor{cR1}{RGB}{232,128,72}
\definecolor{cR2}{RGB}{150,40,90}
\definecolor{cR3}{RGB}{70,60,130}
\definecolor{cHL}{RGB}{245,196,60}
\newtheorem{proposition}{Proposition}
\newtheorem{lemma}{Lemma}
\theoremstyle{definition}
\newtheorem{assumption}{Assumption}
\newtheorem{definition}{Definition}
\newtheorem{problem}{Problem}

\newcommand{\arglexmin}{\operatorname*{arg\,lexmin}}
\DeclareMathOperator{\Pred}{Pred}
\DeclareMathOperator{\Desc}{Desc}
\DeclareMathOperator{\Succ}{Succ}
\newcommand{\pos}[1]{\left(#1\right)^{+}}

\newtheorem{theorem}{Theorem}
\newtheorem{corollary}{Corollary}

\newif\ifanonymous
\anonymousfalse 

\begin{document}

\title{MARCO: Mission-Aware Runtime Conflict Resolution for Task-Dependent Multi-Robot Systems}

\ifanonymous
\else
\author{Thang~Tran~Viet$^{\dagger}$\,\orcidlink{0009-0003-4442-9271},
        Thanh~Nguyen~Canh$^{\dagger}$~\orcidlink{0000-0001-6332-1002},~\IEEEmembership{Graduate Student Member,~IEEE},
        Duc~Manh~Do\orcidlink{0009-0006-0869-9815},
        Phuc~Dinh~Van,
        Xiem~HoangVan$^{*}$\orcidlink{0000-0002-7524-6529}
        and Nak Young Chong$^{*}$~\orcidlink{0000-0001-5736-0769},~\IEEEmembership{Senior Member,~IEEE}
\thanks{This work was supported in part by JST SPRING, Japan Grant Number JPMJSP2102. $^{*}$Corresponding author: Xiem HoangVan, Nak Young Chong (e-mail: xiemhoang@vnu.edu.vn, nakyoung@jaist.ac.jp).}
\thanks{$^{\dagger}$Thang Tran Viet and Thanh Nguyen Canh contributed equally to this work.}%
\thanks{Thang Tran Viet, Duc Manh Do, Phuc Dinh Van and Xiem Hoang Van are with Vietnam National University, University of Engineering and Technology, Hanoi, Vietnam.}%
\thanks{Thanh Nguyen Canh and Nak Young Chong are with the School of Information Science, Japan Advanced Institute of Science and Technology, Ishikawa, 923-1211, Japan; Nak Young Chong is also with the Department of Robotics, Hanyang University, Gyeonggi-do, 15588, Korea.}
\thanks{Code and video are publicly available at \url{https://github.com/pairs-lab/MACRO}.}}
\markboth{IEEE Transactions on Automation Science and Engineering}%
{Tran Viet \MakeLowercase{\textit{et al.}}: Mission-Aware Runtime Coordination over Task Graphs for Multi-Robot Systems}
\fi

\maketitle

\begin{abstract}
Multi-robot systems executing task-dependent missions in constrained environments frequently encounter motion conflicts at shared resources such as aisles, intersections, and doorways. While existing online conflict-resolution methods rely on local priorities or path-level costs, they often overlook the mission-level impact of delays propagated through task dependencies. Conversely, online task-motion replanning is computationally expensive. This article presents MARCO, a mission-aware conflict-resolution framework that evaluates alternative resolutions according to their effect on the remaining mission makespan. MARCO combines an offline chain-based branch-and-bound assignment (Chain-BnB) with an online conflict-resolution method, Multi-branch Disjunctive Graph Search (MDGS). MDGS models candidate actions, including waiting, rerouting, and coordinated multi-robot clearance maneuvers, as branches of an execution graph that captures both robot motion and remaining task dependencies. It then selects the action with the smallest predicted makespan. Under an event-triggered execution scheme, committed decisions remain free of collisions and circular waits despite execution delays. Simulation results show that MARCO consistently completes all tested missions and reduces makespan by up to 11.0\% compared with representative local decision rules. Experiments in AI2-THOR and on physical robots further demonstrate the practicality of the proposed framework. Mission-aware conflict resolution thus can substantially improve mission efficiency without the computational cost of repeated task-motion replanning.

\textit{Note to Practitioners}---Mobile robot fleets in warehouses, hospitals, and manufacturing facilities often execute interdependent tasks while sharing bottlenecks such as aisles, intersections, and doorways. Local traffic rules resolve conflicts efficiently but may degrade mission performance because delays can propagate through task dependencies. Repeated global replanning can address this issue but is often too computationally expensive for online use. The proposed framework resolves conflicts based on their predicted impact on the remaining mission completion time. When a conflict is detected, it evaluates a bounded set of alternatives, including coordinated multi-robot maneuvers, and selects the one expected to minimize makespan. The resulting decision is represented as a passage order rather than a fixed schedule, enabling robust execution despite delays. Because the framework interfaces with robots through standard waypoint commands, it can be integrated with existing navigation systems. Although the current implementation assumes known task durations and homogeneous robots, it provides a practical and computationally efficient approach for improving mission-level performance without repeated global replanning. This work highlights the importance of incorporating task dependencies into online traffic management rather than relying solely on local motion costs.

\end{abstract}


\IEEEpeerreviewmaketitle


\section{Introduction}
\label{sec:introduction}
\IEEEPARstart{M}{ultiple} mobile robots are increasingly deployed in intralogistics environments, where racks and aisles create narrow corridors, doorways, and dead ends \cite{draganjac2016decentralized,pinkam2016,hoenig2019adg}. Fleet operation requires both task allocation and motion coordination, which are coupled through task dependencies. For example, a robot may pick up a package only after another robot has delivered it \cite{ZhangAAMAS22,kedia2022pccbs}. Consider two robots meeting head-on in an aisle too narrow to pass. A local policy may let the robot closer to a side pocket yield, but this need not minimize the overall makespan. If the other robot is carrying a load required by downstream tasks, delaying it can have system-wide consequences. Moreover, resolving the conflict may require additional robots to move if the pocket is occupied. Since the importance of a robot depends on the evolving mission state, the best resolution cannot be determined in advance and must be decided at runtime.

Planning tasks and robot motions jointly captures these dependencies \cite{ZhangAAMAS22,kedia2022pccbs,parimi2026lnsprecedence,qiu2025integrated}. However, the resulting problem is NP-hard, making frequent re-planning impractical. Execution policies avoid re-solving by following a precomputed plan, but their fixed passing orders can cause unnecessary delays when execution deviates from the plan \cite{hoenig2019adg}. Online methods resolve conflicts efficiently using priority rules \cite{okumura2022pibt,pecora2018loosely,mannucci2021provably} or by switching passing orders \cite{berndt2024receding,FengICAPS24,SuAAAI24}. Yet they optimize motion-level metrics, such as travel distance or waiting time, rather than mission completion time.

\begin{figure}[!t]
    \centering
    \includegraphics[width=0.98\linewidth]{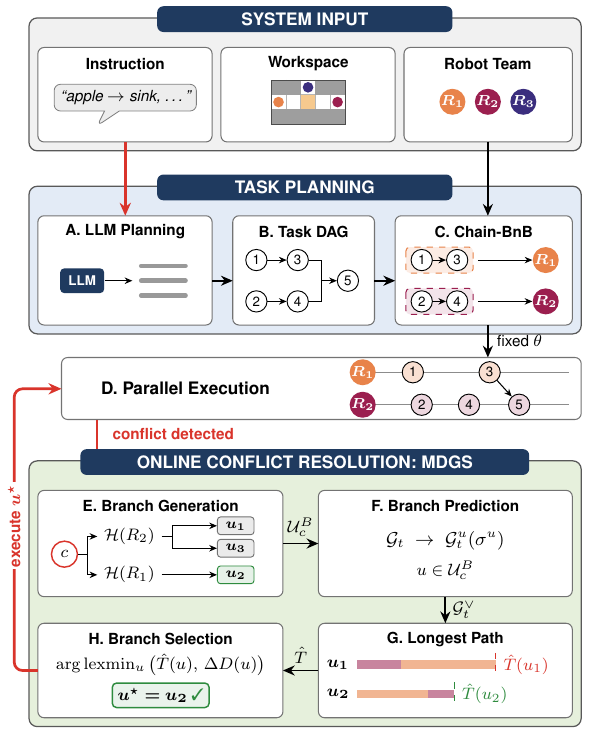}
    \caption{Overview of MARCO: offline task planning (A--C), parallel execution (D), and online conflict resolution by MDGS (E--H).}
    \label{fig:framework}
\end{figure}

This paper addresses this gap with a simple principle: spatial conflicts should be resolved according to their impact on the remaining mission makespan rather than the motion cost of the robots involved. Since this coordination problem is strongly NP-hard even for fixed paths (Proposition~\ref{prop:hardness}), we keep task assignments fixed and avoid exact runtime optimization. Instead, we propose MARCO, a two-level Mission-Aware Runtime Coordination framework (Fig.~\ref{fig:framework}). Offline, a chain-based branch-and-bound search (Chain-BnB) assigns dependency chains of the task DAG to robots. Online, Multi-branch Disjunctive Graph Search (MDGS) resolves each conflict as it arises. Unlike methods that only switch passing orders on fixed paths~\cite{berndt2024receding,FengICAPS24,SuAAAI24}, MDGS evaluates a bounded set of alternative execution graphs, representing complete conflict resolutions ranging from waiting and rerouting to coordinated clearance by multiple robots, and executes the one with the smallest predicted remaining makespan. Our main contributions are: 
\begin{itemize} 
\item \textbf{Mission-coupled execution graph.} We introduce a disjunctive execution graph that couples robot motion and task dependencies, enabling the mission-level impact of local conflicts to be estimated through slack. 
\item \textbf{Mission-aware conflict resolution.} We present MDGS, which searches bounded graph edits, including multi-robot clearance maneuvers, and commits the edit with the smallest predicted remaining makespan. The resulting execution remains collision-free and deadlock-free under delays. 
\item \textbf{Two-level coordination framework.} We develop MARCO, which combines MDGS with Chain-BnB, an exact dependency-chain assignment method, with interaction between the two levels mediated solely through the execution graph. 
\end{itemize}

\section{Related Work}
\label{sec:related_work}

\subsection{Multi-Robot Task Allocation and Scheduling}
Multi-robot task allocation (MRTA)~\cite{gerkey2004formal} assigns and schedules tasks across a team of robots under capability and mission constraints. Precedence constraints have been addressed through the joint allocation and scheduling of precedence-constrained tasks~\cite{Bischoff2020} and through task-graph-based coordination methods~\cite{GosrichICRA23}. More recently, planners based on large language models (LLMs) have used task DAGs as an interface between language instructions and multi-robot execution, combining them with optimization-based allocation~\cite{obata2025lipllm} or online scheduling~\cite{nguyen2026osdag}. Runtime adaptation has primarily focused on the task level, for example through task reallocation under execution uncertainty~\cite{Choudhury2022}. However, these approaches generally treat navigation as conflict-free travel between task locations and delegate robot interactions to a lower-level motion planner. Task reallocation is also often unnecessary for localized conflicts that do not invalidate the assignment but still affect mission completion through task dependencies. In contrast, MARCO keeps both the task DAG and the task assignment fixed and couples them with robot motion through a disjunctive execution graph, enabling conflict-resolution decisions to be evaluated directly by their impact on the remaining mission makespan.

\subsection{Multi-Robot Conflict Resolution}

Multi-agent path finding optimizes motion-level objectives, whereas in our setting collision-free motion is only a constraint and the objective is the makespan of a mission with dependent tasks. Precedence-aware extensions of conflict-based search (CBS)~\cite{sharon2015cbs} enforce precedence relations between goals~\cite{ZhangAAMAS22}, incorporate task durations and a makespan objective~\cite{kedia2022pccbs}, or improve scalability~\cite{parimi2026lnsprecedence}, while integrated formulations jointly optimize assignment and routing~\cite{qiu2025integrated}. These methods compute a plan before execution, so execution-time conflicts generally require re-solving the underlying planning problem. Online approaches replan within a rolling horizon~\cite{li2021rhcr}, model shared space as a sequential resource~\cite{reveliotis2011conflict}, adapt mission priorities~\cite{proia2026decentralized}, or coordinate reactively using priority rules~\cite{draganjac2016decentralized,okumura2022pibt} or critical sections~\cite{pecora2018loosely,mannucci2021provably}. When optimization is performed, the objective is typically throughput, travel cost, or waiting time, without accounting for task durations and precedence constraints. In contrast, MARCO resolves conflicts online without re-solving the joint planning problem and evaluates each alternative by its predicted impact on the remaining mission makespan.

The closest line of work is action-dependency-graph execution, which improves robustness of a precomputed plan under execution delays~\cite{hoenig2019adg}. Subsequent methods switch passing orders online~\cite{berndt2024receding,FengICAPS24,SuAAAI24} or reason over temporal and action-plan graphs under timing uncertainty~\cite{yan2026winktpg,chung2026executable}. Alternative-graph formulations in job-shop scheduling and train management~\cite{mascis2002blocking,dariano2008reordering} are the closest predecessors of our execution graph. However, these approaches optimize vehicle delays rather than missions with task dependencies shared across robots, and precedence-graph methods assume fixed paths even when clearing a blocked passage may require several robots to move. Clearance methods, including Push and Swap~\cite{luna2011push}, priority inheritance~\cite{okumura2022pibt}, and glued-node avoidance~\cite{xing2024glued}, can free blocked passages through coordinated robot motions but seek any feasible resolution irrespective of its mission-level cost. MARCO extends the execution graph with the task DAG of all robots and supports graph edits beyond pair reorientation, including rerouting and composed clearances. Using a recursion similar to these clearance methods, MDGS generates alternative clearances and selects among them, together with waiting and rerouting, according to their predicted effect on the remaining mission makespan.

\section{Problem Formulation}
\label{sec:problem}

We consider a planar workspace $\mathcal{W}\subset\mathbb{R}^{2}$ with free space $\mathcal{F}$ and a set of robots $\mathcal{R}$. Each robot $R_i$ is modeled as a disc of safety radius $\epsilon_i$ centered at $\mathbf{z}_i(t)\in\mathcal{F}$. Robots $R_i$ and $R_j$ are in collision if $\|\mathbf{z}_i(t)-\mathbf{z}_j(t)\|_2<\epsilon_i+\epsilon_j$, implying that robots cannot pass one another in sufficiently narrow passages. Assumption~\ref{as:nominal} is used only for planning and prediction. During execution, decisions are based on observed states, and our safety guarantees hold under arbitrary finite deviations from the nominal durations.

\begin{assumption}[Nominal model] \label{as:nominal} 
The workspace is static and known. Robots are holonomic with first-order kinematics and either remain stationary or traverse edges of an 8-connected grid graph over $\mathcal{F}$ at a common speed $\nu>0$. Consequently, traversing a diagonal edge takes $\sqrt{2}$ times longer than traversing an axis-aligned edge. Each task $v$ has a nominal duration $d_v>0$, and robots may differ in their task capabilities.
\end{assumption}

\subsection{Mission and Task Assignment}
\label{subsec:assignment_problem}

The mission is represented by a DAG $G=(V,\mathcal{E}_G)$ of atomic tasks, where each edge $(v,v')\in\mathcal{E}_G$ requires task $v$ to finish before task $v'$ can begin. Let $\mathcal{R}^{\mathrm{cand}}_v$ denote the robots capable of executing task $v$. A configuration $\theta=(\rho,\pi)\in\Theta$ consists of a task-to-robot assignment $\rho(v)\in\mathcal{R}^{\mathrm{cand}}_v$ and, for each robot $R$, an ordering $\pi_R$ of its assigned tasks. The orderings must be compatible with some topological ordering of $G$, preventing cyclic inter-robot dependencies. Let $\bar T(\theta)$ and $\bar D(\theta)$ denote the makespan and total travel distance obtained when robots execute their assigned tasks according to $\pi$ and travel along shortest paths at speed $\nu$. The assignment objective is \begin{equation} 
\theta^\star \in \arglexmin_{\theta\in\Theta} \bigl(\bar T(\theta),\bar D(\theta)\bigr), 
\label{eq:assignment_objective} 
\end{equation} 
where lexicographic minimization prioritizes makespan over travel distance. In our framework, this problem is solved exactly over a restricted configuration space $\Theta_{\mathrm{chain}}\subseteq\Theta$, after which $\rho$ and $\pi$ remain fixed during execution.

\subsection{Execution Graph}
\label{subsec:execution_graph}

Given $\theta$ and robot paths, the remaining work of each robot is represented as a chain of \emph{activities} consisting of task executions and motion segments. The remaining route of robot $R_i$ is parameterized by arc length as $\mathbf{p}_i(x)$, $x\in[0,\ell_i]$, measured from its current position and traversed monotonically. Rather than partitioning the workspace a priori, MARCO identifies where robots can potentially interact. For robots $R_i$ and $R_j$ in a conflict group $\mathcal{R}_c$, whose remaining activities within the prediction horizon are $\mathcal{A}_c$, the \emph{collision set} is \begin{equation} 
\small \mathcal{O}_{ij} = \bigl\{ (x,x')\in X_i\times X_j : \|\mathbf{p}_i(x)-\mathbf{p}_j(x')\|_2 < \epsilon_i+\epsilon_j \bigr\}, 
\label{eq:regions} 
\end{equation} 
where $X_i\subseteq[0,\ell_i]$ denotes the portion of the route covered by $\mathcal{A}_c$. Each connected component $\kappa$ of $\mathcal{O}_{ij}$ is a \emph{critical section}, with projections $I_i(\kappa)$ and $I_j(\kappa)$ onto the two routes. Critical sections are defined between pairs of robots rather than regions of space, allowing different interactions to overlap spatially. Let $\mathcal{K}_t$ be the set of sections associated with unfinished activities. Splitting routes at all interval boundaries partitions them into activities, each either inside or outside a section. For an activity $n$, let $\zeta(n)\subseteq\mathcal{K}_t$ denote the sections containing it; $n$ is a \emph{free segment} if $\zeta(n)=\varnothing$. If robots $R_i$ and $R_j$ collide at positions $x$ and $x'$, then there exists a section $\kappa$ such that 
\begin{equation} 
x\in I_i(\kappa), \qquad x'\in I_j(\kappa). 
\label{eq:coverage} 
\end{equation} 
Thus, robots need to be coordinated only within critical sections, while interactions outside the prediction horizon or with other robots are handled by the runtime conflict detector (Section~\ref{subsec:conflict_detection}). The activities of $R_i$ contained in $I_i(\kappa)$ form its \emph{occupancy block} $b_i(\kappa)$. Each block belongs to a single robot and section, and has a first activity $\mathrm{first}(b)$ and last activity $\mathrm{last}(b)$. A block is \emph{terminal} if it ends the robot's remaining activity chain; a robot with no remaining activities is represented as a stationary terminal node.

\begin{definition}[Execution graph]
\label{def:execution_graph}
At time $t$, the execution graph is $\mathcal{G}_t=(\mathcal{N}_t,\mathcal{E}^{\mathrm{fix}}_t,\mathcal{P}_t)$. Its node set $\mathcal{N}_t$ contains all unfinished task and motion nodes, together with a stationary terminal node of duration $0$ for each robot without remaining activities. Each node $n$ has a nominal remaining duration $w_n\ge0$ and a release time $\eta_n\ge0$, both measured from $t$, where $\eta_n=0$ for nodes already in progress. The fixed-edge set $\mathcal{E}^{\mathrm{fix}}_t = \mathcal{E}^{\mathrm{task}}_t \cup \mathcal{E}^{\mathrm{seq}}_t$ encodes task dependencies and the activity order of each robot. For every precedence $(v,v')$ with $\rho(v)\neq\rho(v')$, $\mathcal{E}^{\mathrm{task}}_t$ contains an edge from $v$ to the first motion node leading to $v'$, or directly to $v'$ if the assigned robot is already at its location. This reflects the dispatch rule of Section~\ref{subsec:dispatch}, under which the motion toward $v'$ begins only after $v$ completes. For each critical section $\kappa\in\mathcal{K}_t$ between robots $R_i$ and $R_j$, let $b=b_i(\kappa)$ and $b'=b_j(\kappa)$. The disjunctive set $\mathcal{P}_t$ contains the pair $\{(b,b'),(b',b)\}$, representing the alternative passing orders through $\kappa$. If one robot is already inside its interval, the pair is oriented accordingly, placing its block first. If both robots are already inside, no orientation is consistent with the observation.
\end{definition}

\begin{figure}[!t]
    \centering
    \includegraphics[width=\columnwidth]{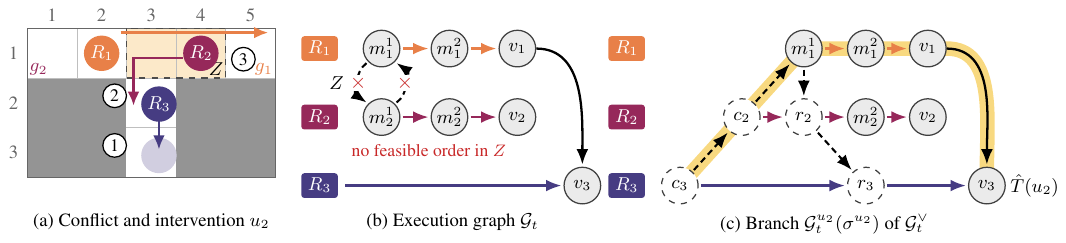}
    \caption{Running example: branch $u_2$ as an edit of the execution graph. $m_i^j$: $j$-th motion of $R_i$; $v_i$: task; dashed circles: inserted clearance ($c_i$) and return ($r_i$) motions; arrows: within-robot order (colored), task precedences (solid black), and selected orientations (dashed black). (a) Workspace and execution order (circled numbers). (b) $\mathcal{G}_t$, with the infeasible pair in $Z$ as crossed arcs. (c) $\mathcal{G}^{u_2}_t(\sigma^{u_2})$ and its longest path. Motions are not split at interval endpoints.}
    \label{fig:execgraph}
\end{figure}

In Definition~\ref{def:execution_graph}, $w_n$ equals $d_v$ (or its remaining portion) for a task node and the remaining path length divided by $\nu$ for a motion node. Consequently, every unstarted node inside a critical section has positive duration, whereas only free segments may have $w_n=0$. Fig.~\ref{fig:execgraph}(b) illustrates the execution graph for the running example. The disjunctive pairs in $\mathcal{P}_t$ represent the decisions left open by the graph. A \emph{selection} $\sigma$ chooses one arc from each pair, consistent with any observed orientations. Choosing $(b,b')$ induces the edge $(\mathrm{last}(b),\mathrm{first}(b'))$, ensuring that the second robot enters the section only after the first has exited. Let $\mathcal{E}(\sigma)$ denote the set of all induced edges. The resulting graph is \[ \mathcal{G}_t(\sigma) = \bigl( \mathcal{N}_t, \mathcal{E}^{\mathrm{fix}}_t \cup \mathcal{E}(\sigma) \bigr), \] with predecessor and successor sets $\Pred_{\sigma}(n)$ and $\Succ_{\sigma}(n)$. An edge connecting nodes of different robots is called a \emph{cross-robot} edge.

\begin{definition}[Realizable selection] \label{def:realizable} 
A selection $\sigma$ is \emph{realizable} if (i) $\mathcal{G}_t(\sigma)$ is acyclic; (ii) no selected arc $(b,b')$ leaves a terminal block $b$; and (iii) every node $n$ with a cross-robot predecessor or $\eta_n>0$ is either the first node of its robot or follows a node $n^-$ satisfying $\zeta(n^-)\subseteq\zeta(n)$. Hence, a robot may wait only within critical sections whose occupancy blocks it already holds. \end{definition}

If $\mathcal{G}_t(\sigma)$ is acyclic, the earliest completion times and the remaining mission makespan, measured from time $t$, are 
\begin{align} 
F_n(\sigma) &= w_n+\max\Bigl\{\eta_n,\max_{n'\in\Pred_{\sigma}(n)}F_{n'}(\sigma)\Bigr\}, \label{eq:exec_timing} \\ T_t(\sigma) &= \max_{n\in\mathcal{N}_t}F_n(\sigma), 
\label{eq:makespan_lp} \end{align} 
where the inner maximum in~\eqref{eq:exec_timing} is $0$ when $n$ has no predecessors. Equivalently, $T_t(\sigma)$ is the length of the longest node-weighted path in $\mathcal{G}_t(\sigma)$, where a path starting at node $n$ is released at time $\eta_n$. The graph is a disjunctive graph in the sense of shop scheduling~\cite{balas1969machine,mascis2002blocking}, augmented with task-precedence edges between robots. The \emph{tail} and \emph{slack} of a node are 
\begin{align} 
q_n(\sigma) &= \max_{n'\in\Succ_{\sigma}(n)} \bigl(w_{n'}+q_{n'}(\sigma)\bigr), \label{eq:tail} \\ s_n(\sigma) &= T_t(\sigma)-F_n(\sigma)-q_n(\sigma), 
\label{eq:slack} 
\end{align} 
with $q_n(\sigma)=0$ if $n$ has no successors. The tail is the longest remaining work that must follow $n$, whereas the slack is the delay that $n$ can absorb without increasing the mission makespan. Since $F_n+q_n$ is the length of a path through $n$, $s_n(\sigma)\ge0$. Nodes with zero slack are \emph{critical}. A schedule assigns non-preemptive start times $S_n\ge0$, with $S_n=0$ for nodes already in progress at time $t$. It is \emph{consistent} with $\sigma$ if $S_n\ge\eta_n$ and $S_n\ge S_{n'}+w_{n'}$ for every edge $(n',n)$ in $\mathcal{G}_t(\sigma)$. Since execution up to time $t$ respects all graph constraints, the head of every cross-robot edge is necessarily unstarted. Lemma~\ref{lem:selection} extends the classical disjunctive-graph result to three features of our setting: disjunctive pairs are defined over occupancy blocks rather than individual operations, free segments may have zero duration, and some nodes may already be in progress at time $t$.

\begin{lemma}[Earliest schedule of a selection]
\label{lem:selection}

If $\mathcal{G}_t(\sigma)$ is acyclic, \eqref{eq:exec_timing} defines a consistent schedule that completes every node no later than any other consistent schedule. Consequently, no consistent schedule can achieve a makespan smaller than $T_t(\sigma)$. Let $\alpha_b$ and $\beta_b$ denote the start time of $\mathrm{first}(b)$ and the completion time of $\mathrm{last}(b)$, respectively. Then every consistent schedule satisfies, for every pair of paired blocks, 
\begin{equation} 
\beta_b\le\alpha_{b'} \;\lor\; \beta_{b'}\le\alpha_b. \label{eq:disj} 
\end{equation} 
If $\mathcal{G}_t(\sigma)$ contains a cycle, no consistent schedule exists. 
\end{lemma}

\begin{proof}

Since $\mathcal{G}_t(\sigma)$ is acyclic, its nodes can be processed in topological order. Eq.~\eqref{eq:exec_timing} assigns each node its earliest feasible completion time, and therefore no consistent schedule can complete any node earlier. A robot occupies the interval of block $b$ throughout $[\alpha_b,\beta_b]$, including any waiting. If $(b,b')$ is the selected arc, then the induced edge $(\mathrm{last}(b),\mathrm{first}(b'))$ implies $\alpha_{b'}\ge\beta_b$, establishing~\eqref{eq:disj}. If $\mathcal{G}_t(\sigma)$ contains a cycle $C$, then $C$ must include a cross-robot edge, since within-robot edges form chains. Let $n$ be the head of such an edge. By construction, $n$ is unstarted and therefore has $w_n>0$. Summing the scheduling constraints along $C$ yields \[ 0 \ge \sum_{n'\in C} w_{n'} \ge w_n > 0, \] a contradiction. Hence, no consistent schedule exists.
\end{proof}

\subsection{Problem Statement}
\label{subsec:problem_statement}

When no realizable selection exists, or when a better one requires modifying robot motions, the activities themselves must be edited. To this end, we introduce \emph{interventions}. MARCO maintains a current selection $\sigma_t$, consistent with the observed or planned order in which robots enter critical sections. The execution state $X_t$ consists of the robot states, task progress, and $(\mathcal{G}_t,\sigma_t)$. Conflicting robots are grouped into active conflict groups $\mathcal{R}_c\subseteq\mathcal{R}$. Since coordinated maneuvers may involve multiple robots, MARCO branches over complete interventions rather than individual robot actions. For an intervention $u$, let \[ \Delta D(u)=\pos{\hat D(u)-\hat D_0}, \qquad \pos{y}=\max\{y,0\}, \] denote its additional travel distance, where $\hat D(u)$ and $\hat D_0$ are the remaining travel distances with and without $u$, respectively.

\begin{definition}[Intervention and branching graph]
\label{def:branching}

An \emph{intervention} $u$ for a conflict group $\mathcal{R}_c$ may reorient disjunctive pairs in $\mathcal{P}_t$ and modify the unfinished motion activities of its robots through rerouting or inserted clearance-and-return maneuvers. Task nodes, task-precedence edges $\mathcal{E}^{\mathrm{task}}_t$, and the assignment $\theta$ remain unchanged. The intervention produces an execution graph $\mathcal{G}^u_t=(\mathcal{N}^u_t,\mathcal{E}^{\mathrm{fix},u}_t,\mathcal{P}^u_t)$. Given a set of interventions $\mathcal{U}$, the \emph{branching execution graph} $\mathcal{G}^{\vee}_t$ is the family $\{\mathcal{G}^u_t\}_{u\in\mathcal{U}}$ together with the constraint that exactly one branch is selected. All branches share the nodes and edges unaffected by the conflict group $\mathcal{R}_c$.
\end{definition}

\begin{problem}[Mission-aware runtime coordination]
\label{prob:ideal}

Given the execution state $X_t$, the objective is to find \begin{equation} 
(u^\star,\sigma^\star) \in \arglexmin_{u\in\mathcal{U}(X_t),\ \sigma\in\Sigma_t^u} \bigl(T_t^u(\sigma),\Delta D(u)\bigr), \label{eq:ideal_objective} 
\end{equation} 
where $\Sigma_t^u$ is the set of realizable selections of $\mathcal{G}_t^u$, $\mathcal{U}(X_t)$ is the set of admissible interventions for $X_t$ (Definition~\ref{def:branching}), and $T_t^u(\sigma)$ is the remaining makespan of $\mathcal{G}_t^u(\sigma)$ as defined by~\eqref{eq:makespan_lp}. Thus, interventions are compared primarily by their predicted remaining makespan and, secondarily, by the additional travel distance they incur.
\end{problem}

\begin{proposition}[Hardness]
\label{prop:hardness}

Problem~\ref{prob:ideal} is strongly NP-hard, even when robot paths are fixed, $\mathcal{U}(X_t)$ contains only the empty intervention, there are no inter-robot task precedences, and all robots traverse the same three critical sections in the same order.
\end{proposition}

\begin{proof}

Consider a three-machine flow-shop instance with positive processing times $p_{j1},p_{j2},p_{j3}$, for which makespan minimization is strongly NP-hard. Map each job $j$ to a robot whose route traverses three distant spots $Z_1,Z_2,Z_3$ in this order. At each spot, every pair of robots shares a critical section, and all robots start outside these sections. The durations of the corresponding occupancy blocks are $p_{j1},p_{j2},p_{j3}$, with zero-duration free segments between and after them. Thus, waiting occurs only outside critical sections, no block is terminal, all release times are zero, and $\mathcal{E}^{\mathrm{task}}_t=\varnothing$. The resulting execution graph is exactly the disjunctive graph of the flow-shop instance: selections correspond to machine orders at the three spots. By Lemma~\ref{lem:selection}, the earliest consistent schedule has the same makespan as the corresponding flow-shop schedule. Hence, an optimal solution of Problem~\ref{prob:ideal} yields an optimal flow-shop schedule and vice versa. The reduction is polynomial and preserves all numerical values.
\end{proof}

Proposition~\ref{prop:hardness} implies that solving Problem~\ref{prob:ideal} exactly at runtime is intractable. MDGS therefore preserves the objective while restricting the search space in three ways: 
\begin{itemize} \item[(S1)] \emph{Bounded candidates.} 
Only interventions for the active conflict group $\mathcal{R}_c$ are considered. A search budget $B$ limits the candidates to a finite set $\mathcal{U}_c^B(X_t)\subseteq\mathcal{U}(X_t)$. 
\item[(S2)] \emph{One selection per branch.} 
Each intervention $u$ induces a single selection $\sigma^u$. Existing orientations from $\sigma_t$ are retained unless modified by $u$, while new pairs $\mathcal{P}^{\mathrm{new}}(u)=\mathcal{P}_t^u\setminus\mathcal{P}_t$ are oriented by a fixed rule. 
\item[(S3)] \emph{Finite horizon.} 
Critical sections are generated and oriented only within a finite prediction horizon. Interactions beyond the horizon are handled when they become active. \end{itemize}

\begin{problem}[Bounded branch selection]
\label{prob:runtime}

Given the execution state $X_t$, an active conflict group $\mathcal{R}_c$, and the candidate set $\mathcal{U}_c^B(X_t)$ induced by the branching execution graph $\mathcal{G}_t^\vee$, find \begin{equation} 
u_c^\star \in \arglexmin_{u\in\mathcal{U}_c^B(X_t)} \bigl(\hat T(u),\Delta D(u)\bigr). 
\label{eq:runtime_objective} 
\end{equation}
\end{problem}

For a branch $u$, let $\hat T(u)$ denote the predicted remaining makespan of $\mathcal{G}_t^u(\sigma^u)$ computed using~\eqref{eq:exec_timing}--\eqref{eq:makespan_lp} under assumptions (S2) and (S3). If $\sigma^u$ is not realizable, we set $\hat T(u)=+\infty$. Because of (S3), $\hat T(u)$ is a prediction rather than a guarantee of the remaining makespan. Restrictions (S1) and (S2) affect only the search space, whereas (S3) also removes disjunctive pairs beyond the prediction horizon. Consequently, for any realizable selection $\sigma$ that extends $\sigma^u$ while keeping the activities fixed, $\hat T(u)$ is a lower bound on the corresponding makespan $T_t^u(\sigma)$. Since $\mathcal{E}^{\mathrm{task}}_t\subseteq\mathcal{E}^{\mathrm{fix}}_t$, a longest path in $\mathcal{G}_t^u$ may span multiple robots, propagating from one robot's motion to another robot's downstream task. Therefore, each branch is evaluated with respect to the completion time of the entire remaining mission rather than the local cost of the conflict group.

\section{Properties of the Execution Graph}
\label{sec:properties}

The value of mission-level scoring rests on three properties of the execution graph. A realizable selection remains safe under execution delays, the mission-level cost of a passing order is characterized by slack, and objectives based solely on motion costs can be arbitrarily suboptimal.

\subsection{Safe Execution under Delays}
\label{subsec:safety}

Lemma~\ref{lem:selection} concerns the nominal schedule. During execution, however, activity durations may deviate from $w_n$, for example when robots slow down to accommodate local interactions. MARCO therefore enforces only the precedence relations encoded by the execution graph rather than the predicted timings. This is sufficient to guarantee safe execution.

\begin{definition}[Event-triggered execution]
\label{def:event}

A realizable selection $\sigma$ is executed in an \emph{event-triggered} manner if each node starts as soon as it is released and all predecessors in $\mathcal{G}_t(\sigma)$ have been observed to complete, and never earlier. In addition, each robot remains within the swept footprint of its current activity.
\end{definition}

\begin{theorem}[Order-based safety under delays]
\label{thm:safety}

Let $\sigma$ be a realizable selection of $\mathcal{G}_t$ executed in an event-triggered manner. If each node requires a finite, but otherwise arbitrary, completion time once started, then (i) no two robots in a common conflict set $\mathcal{A}_c$ collide while executing, or waiting at the end of, their activities; and (ii) every node in $\mathcal{N}_t$ completes in finite time. Hence, deadlock cannot occur.
\end{theorem}

\begin{proof}

For (ii), process the acyclic graph $\mathcal{G}_t(\sigma)$ in topological order. Each node starts once its finitely many predecessors have completed and, by assumption, completes after finite time. Induction on the topological order therefore shows that all nodes complete in finite time, ruling out circular waits. 

For (i), suppose robots $R_i$ and $R_j$ collide while executing activities in $\mathcal{A}_c$. By~\eqref{eq:coverage}, their positions lie in a common critical section $\kappa$, so each robot must occupy its corresponding block $b=b_i(\kappa)$ and $b'=b_j(\kappa)$. Let $(b,b')$ be the selected arc. Since $R_j$ has entered $b'$, the predecessor relation induced by $(b,b')$ implies that $\mathrm{last}(b)$ has completed. By Definition~\ref{def:realizable}(ii)--(iii), $R_i$ cannot remain inside $I_i(\kappa)$ after completing $b$. Hence $R_i$ has already left the section, contradicting the assumption that both robots simultaneously occupy $\kappa$.
\end{proof}

Theorem~\ref{thm:safety} does not depend on Assumption~\ref{as:nominal}. Delays affect when robots traverse a critical section but not the order enforced by the execution graph, similar to action-dependency graphs~\cite{hoenig2019adg}. The theorem applies to robots within a common conflict event; interactions between different events are handled by the runtime conflict detector, which merges the corresponding groups when necessary. The theorem guarantees safety and progress for a realizable selection, but it does not guarantee that such a selection exists.

\subsection{How a Local Delay Reaches the Mission}
\label{subsec:slack}

While Theorem~\ref{thm:safety} makes the passing order sufficient for safety, its cost is determined by how delays propagate through the remaining mission. This relationship is captured by Proposition~\ref{prop:slack}. Like the total float of critical-path analysis, the slack depends on the remaining work downstream of a node. Unlike classical critical-path analysis, however, the tail $q_n$ propagates across robots through $\mathcal{E}^{\mathrm{task}}_t$, so the slack of a motion node captures its impact on downstream tasks performed by other robots. For a single conflict, slack directly determines the cost of a passing order.

\begin{proposition}[Delay propagation]
\label{prop:slack}

Let $\mathcal{G}_t(\sigma)$ be acyclic with makespan $T$. If the completion of a node $n$ is delayed by $\delta\ge0$ through an increase in either $w_n$ or $\eta_n$, with all other quantities unchanged, then the resulting makespan is \begin{equation} 
T' = \max\bigl\{T,\;F_n+\delta+q_n\bigr\} = T+\pos{\delta-s_n}. \label{eq:slack_rule} 
\end{equation}
\end{proposition}

\begin{proof}

Nodes that are not descendants of $n$ retain their completion times. For a descendant $n'$, let $q_{nn'}$ denote the length of the longest node-weighted path from $n$ to $n'$, excluding $w_n$. Applying~\eqref{eq:exec_timing} inductively in topological order yields $F'_{n'} = \max\{F_{n'},\,F_n+\delta+q_{nn'}\}$. Taking the maximum over all nodes gives $T' = \max\{T,\;F_n+\delta+q_n\}$, where $q_n=\max_{n'} q_{nn'}$. Using $s_n=T-F_n-q_n$ from~\eqref{eq:slack} then yields $T' = T+\pos{\delta-s_n}$.
\end{proof}

\begin{corollary}[Cost of a passing order]
\label{cor:order}

Let $\{(b,b'),(b',b)\}$ be an unoriented pair in an acyclic graph with completion times $F^0$, makespan $T^0$, and slacks $s^0$. If adding the arc $(b,b')$ preserves acyclicity, the resulting makespan is 
\begin{equation} 
\begin{aligned} T' &= T^0+\pos{\delta_{b'}-s^0_{\mathrm{first}(b')}}, \\ \delta_{b'} &= \pos{ F^0_{\mathrm{last}(b)} - \bigl(F^0_{\mathrm{first}(b')}-w_{\mathrm{first}(b')}\bigr) }, \end{aligned} 
\label{eq:order_cost} 
\end{equation} where $\delta_{b'}$ is the waiting time imposed on $R(b')$ by selecting $(b,b')$.

\end{corollary}

\begin{proof}

Since the graph remains acyclic, $F^0_{\mathrm{last}(b)}$ is unchanged. Adding the edge $(\mathrm{last}(b),\mathrm{first}(b'))$ is equivalent to increasing the release time of $\mathrm{first}(b')$ to $F^0_{\mathrm{last}(b)}$, thereby delaying its completion by $\delta_{b'}$. The result then follows directly from Proposition~\ref{prop:slack}.
\end{proof}

Corollary~\ref{cor:order} separates two effects. The wait $\delta_{b'}$ is a \emph{motion-level} quantity determined by the arrival and occupancy times of the two robots, whereas the slack $s^0_{\mathrm{first}(b')}$ is a \emph{mission-level} quantity that incorporates all downstream work through the tail. Consequently, the same waiting time may be fully absorbed for one robot yet increase the mission makespan for another.

\subsection{Mission Terms in the Selection Criterion}
\label{subsec:mission_terms}

Problem~\ref{prob:runtime} evaluates each candidate using the predicted makespan of the entire remaining mission. The next result shows that these mission-level terms are essential: policies based solely on local motion information can be arbitrarily suboptimal.

\begin{proposition}[Motion-only policies]
\label{prop:local_gap}
A policy is \emph{motion-only} if the intervention it selects for a conflict group $\mathcal{R}_c$ depends only on robot motion information, namely robot positions, paths, speeds, and critical sections, and not on $\mathcal{E}^{\mathrm{task}}_t$ or task durations. Then, for every group size $g\ge2$ and every $\Delta>0$, there exists an instance satisfying Assumption~\ref{as:nominal} such that the makespan of the intervention selected by the policy exceeds the optimum of~\eqref{eq:runtime_objective} by at least $\Delta$.
\end{proposition}

\begin{proof}

Let $g$ robots arrive at a junction $Z$ at time $t_Z$, each through a distinct entry corridor and departing through a distinct exit corridor. Assume that traversing $Z$ requires time $p=\Delta/(g-1)$, and that no side space exists for overtaking or clearance maneuvers. Then every feasible branch differs only in the order in which robots pass through $Z$, and all branches have $\Delta D=0$. Because a motion-only policy ignores task information, it selects the same passing order regardless of the downstream task structure. Let $R_Y$ be the robot scheduled last by the selected order. Attach to $R_Y$ a chain of downstream tasks with total duration $\Lambda\ge(g-1)p$, and choose the horizon to include all remaining activities. In this case, $\hat T$ equals the true remaining makespan. Under the selected order, $R_Y$ enters $Z$ last and the makespan is $ t_Z + gp + \Lambda $. If instead $R_Y$ passes first, the makespan becomes $ \max\{t_Z+p+\Lambda,\; t_Z+gp\} = t_Z+p+\Lambda $. The difference is $ (g-1)p=\Delta $. Therefore, the selected motion-only policy is at least $\Delta$ worse than the optimum of~\eqref{eq:runtime_objective}.
\end{proof}

\subsection{MARCO Overview}
\label{sec:method}

Fig.~\ref{fig:framework} summarizes MARCO. Before execution, blocks A--C convert the instruction into a task DAG, and Chain-BnB assigns its dependency chains to robots by solving~\eqref{eq:assignment_objective} (Section~\ref{sec:assignment}). During execution (D), robots perform tasks in parallel subject to the DAG dependencies. When robots are about to interact, MDGS solves Problem~\ref{prob:runtime} (Section~\ref{sec:online}). It generates a bounded set of branches under one priority hypothesis per moving robot (E), constructs the corresponding execution graph and selection for each branch (F), evaluates each branch by the longest path of the graph, i.e., its predicted remaining makespan (G), and commits the branch with the smallest score (H). The resulting plan is executed in an event-triggered manner (D). The offline assignment and online coordination interact only through the execution graph. Chain-BnB fixes the task and within-robot precedence edges, while MDGS modifies only robot motions and passing orders. The theoretical results of this section support MDGS at three points: Theorem~\ref{thm:safety} guarantees safe execution under delays, Proposition~\ref{prop:slack} and Corollary~\ref{cor:order} relate branch costs to the slack of downstream tasks, and Proposition~\ref{prop:local_gap} shows that ignoring these mission-level terms can lead to arbitrarily poor decisions.

\section{Dependency-Aware Task Assignment}
\label{sec:assignment}

We begin with the offline level, which fixes the task and within-robot structure of the execution graph before execution. Chain-BnB, a branch-and-bound search over dependency chains, solves~\eqref{eq:assignment_objective} by partitioning the task DAG into dependency chains and searching over assignments of these chains to robots.

\subsection{Dependency-Chain Construction}

Assigning tasks independently introduces redundant decisions along linear portions of the task DAG. To reduce the search space, tasks are grouped into dependency chains. A chain $\mathcal{C}_j=(v_{j,1},v_{j,2},\ldots)$ is a path in $G$ satisfying two conditions: (i) each task $v_{j,a+1}$ is the unique successor of $v_{j,a}$ and $v_{j,a}$ is the unique predecessor of $v_{j,a+1}$; and (ii) at least one robot can execute every task in the chain, $\bigcap_{v\in\mathcal{C}_j}\mathcal{R}^{\mathrm{cand}}_v\neq\emptyset$. Chains are constructed greedily in topological order. As a result, branching or merging points in the DAG, as well as changes in robot capabilities, become chain boundaries and thus potential handoff points between robots. Let $\Theta_{\mathrm{topo}}\subseteq\Theta$ denote the configurations whose within-robot task orders are consistent with a fixed topological ordering of $G$. Assigning chains rather than individual tasks restricts the search to $\Theta_{\mathrm{chain}}\subseteq\Theta_{\mathrm{topo}}$, excluding only configurations that assign tasks from the same chain to different robots.

\subsection{Branch-and-Bound Assignment Search}

\begin{figure}[h]
\centering
\resizebox{0.92\columnwidth}{!}{%
\begin{tikzpicture}[
  font=\fontsize{10.2}{12}\selectfont,
  >=Latex,
  line width=0.6pt,
  hdr/.style={font=\bfseries\fontsize{11}{13}\selectfont},
  feas/.style={font=\fontsize{10.2}{12}\selectfont},
  task/.style={circle, draw=black!65, line width=0.7pt, minimum size=6.2mm,
    inner sep=0pt, font=\fontsize{10.2}{12}\selectfont},
  taskg/.style={task},
  chainbox/.style={draw=black!40, dash pattern=on 2pt off 1.6pt, fill=black!4,
    rounded corners=2pt, line width=0.6pt},
  carrow/.style={-{Latex[length=1.4mm,width=1.1mm]}, line width=0.6pt},
  rowbg/.style={fill=black!3, draw=none},
  tn/.style={rounded corners=3pt, minimum width=14mm, minimum height=9mm,
    inner sep=1.5pt, align=center, line width=0.7pt},
  tnc1/.style={tn, draw=cR1, fill=cR1!18},
  tnc2/.style={tn, draw=cR2, fill=cR2!14},
  tnc3/.style={tn, draw=cR3, fill=cR3!14},
  tnprune/.style={tn, draw=black!50, fill=black!15},
  pill/.style={rounded corners=2pt, dash pattern=on 2pt off 1.5pt, draw=black!45,
    fill=white, minimum width=10mm, minimum height=5mm, inner sep=1pt,
    text=black!60, font=\fontsize{10.2}{12}\selectfont, line width=0.5pt},
  tedge/.style={-{Latex[length=1.8mm,width=1.5mm]}, draw=black!80, line width=0.7pt},
  tghost/.style={draw=black!35, dash pattern=on 2pt off 1.5pt, line width=0.5pt},
  badge/.style={circle, fill=black!75, text=white, minimum size=4.2mm, inner sep=0pt,
    font=\fontsize{10.2}{12}\selectfont\bfseries}
]
\begin{scope}[on background layer]
\foreach \y in {0,-1.5,-3} \fill[rowbg] (-0.15,\y-0.62) rectangle (11.4,\y+0.62);
\end{scope}

\node[hdr, anchor=west] at (-0.15,0.95) {Chains (fail-first order)};
\node[hdr, anchor=west] at (4.75,0.95) {Search tree};

\draw[chainbox] (0.0,-0.32) rectangle (3.0,0.32);
\node[taskg, fill=cR3!14] (c5) at (0.35,0) {5};
\node[taskg, fill=cR3!14] (c6) at (1.12,0) {6};
\node[taskg, fill=cR3!14] (c7) at (1.88,0) {7};
\node[taskg, fill=cR3!14] (c8) at (2.65,0) {8};
\draw[carrow] (c5) -- (c6); \draw[carrow] (c6) -- (c7); \draw[carrow] (c7) -- (c8);
\node[anchor=west] at (3.1,0.21) {$\mathcal{C}_3$};
\node[feas, anchor=west] at (3.1,-0.23) {$\{R_3\}$};

\draw[chainbox] (0.0,-1.82) rectangle (1.47,-1.18);
\node[task, fill=cR1!18] (c1) at (0.35,-1.5) {1};
\node[task, fill=cR1!18] (c3) at (1.12,-1.5) {3};
\draw[carrow] (c1) -- (c3);
\node[anchor=west] at (1.6,-1.29) {$\mathcal{C}_1$};
\node[feas, anchor=west] at (1.6,-1.73) {$\{R_1,R_2\}$};

\draw[chainbox] (0.0,-3.32) rectangle (1.47,-2.68);
\node[task, fill=cR2!14] (c2) at (0.35,-3) {2};
\node[task, fill=cR2!14] (c4) at (1.12,-3) {4};
\draw[carrow] (c2) -- (c4);
\node[anchor=west] at (1.6,-2.79) {$\mathcal{C}_2$};
\node[feas, anchor=west] at (1.6,-3.23) {$\{R_1,R_2,R_3\}$};

\node[circle, fill=black, inner sep=1.2pt] (root) at (7.2,0.95) {};
\node[anchor=west, feas, text=black!70] at (7.32,0.95) {greedy $T_{\mathrm{inc}}=50.0$\,s};

\node[tnc3] (n1) at (7.2,0) {$\bm{R_3}$\\[-0.5pt]{$\mathrm{LB}_T=18.2$}};
\node[pill] (p1) at (5.55,0) {$R_1$ \textcolor{red}{$\times$}};
\node[pill] (p2) at (8.85,0) {$R_2$ \textcolor{red}{$\times$}};
\draw[tedge]  (root) -- (n1.north);
\draw[tghost] (root) -- (p1.north);
\draw[tghost] (root) -- (p2.north);

\node[tnc1] (nA) at (6.15,-1.5) {$\bm{R_1}$\\[-0.5pt]{$\mathrm{LB}_T=20.1$}};
\node[tnprune] (nB) at (8.25,-1.5) {$\bm{R_2}$\\[-0.5pt]{$\mathrm{LB}_T=48.6$}};
\node[pill] (p3) at (9.95,-1.5) {$R_3$ \textcolor{red}{$\times$}};
\draw[tedge]  (n1.south) -- (nA.north);
\draw[tedge]  (n1.south) -- (nB.north);
\draw[tghost] (n1.south east) -- (p3.north);
\draw[red, line width=1.3pt] ([shift={(-1.1mm,-1.1mm)}]nB.north east) -- ++(2.2mm,2.2mm)
  ([shift={(-1.1mm,1.1mm)}]nB.north east) -- ++(2.2mm,-2.2mm);
\node[anchor=north, feas, text=black!70] at ([xshift=7mm,yshift=-0.3mm]nB.south) {pruned since $\mathrm{LB}_T>T_{\mathrm{inc}}$};

\node[tnc2, line width=1.4pt] (n4) at (6.15,-3)
  {$\bm{R_2}$\\[-0.5pt]{$T=47.3$}};
\node[pill,font=\fontsize{10.2}{12}\selectfont] (p4) at (4.75,-3) {$R_1$ \textcolor{black!55}{$>T_{\mathrm{inc}}$}};
\node[pill,font=\fontsize{10.2}{12}\selectfont] (p5) at (8.15,-3) {$R_3$ \textcolor{black!55}{$>T_{\mathrm{inc}}$}};
\draw[tedge] (nA.south) -- (n4.north);
\draw[tghost] (nA.south) -- (p4.north);
\draw[tghost] (nA.south) -- (p5.north);
\begin{scope}[on background layer]
  \draw[cHL, line width=7pt, opacity=0.6, line cap=round, line join=round]
    (root.center) -- (n1.north) -- (n1.south) -- (nA.north) -- (nA.south) -- (n4.north) -- (n4.center);
\end{scope}
\node[anchor=west, align=left, font=\itshape\fontsize{10.2}{12}\selectfont, text=black!80]
  at (9.15,-3) {new incumbent\\ $T_{\mathrm{inc}} \leftarrow 47.3$};

\node[badge] at (n1.north west) {1};
\node[badge] at (nA.north west) {2};
\node[badge] at (n4.north west) {3};
\node[badge] at (nB.north west) {4};
\end{tikzpicture}}
\caption{Chain-BnB example. Rows are fail-first search levels, badges give the depth-first visiting order, $\times$ marks incapable robots, and gray pills mark siblings pruned by the bound. The highlighted path improves the incumbent from $50.0$ to $47.3$\,s, after which the gray node ($\mathrm{LB}_T=48.6$\,s) is pruned.}
\label{fig:bb_assignment}
\end{figure}
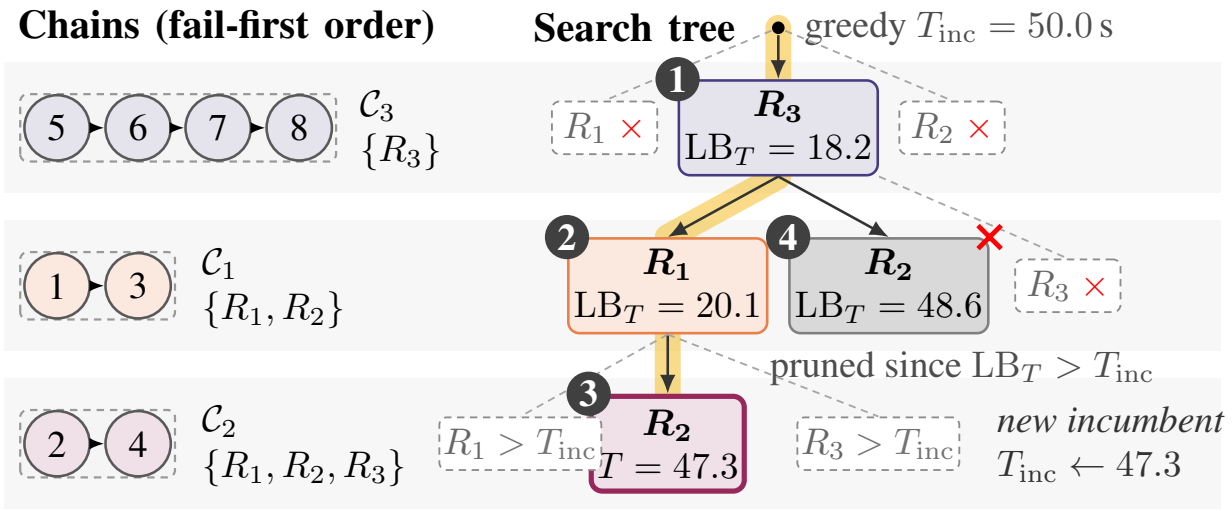

Chain-BnB performs a depth-first branch-and-bound search over $\Theta_{\mathrm{chain}}$, as illustrated in Fig.~\ref{fig:bb_assignment}. Each search level assigns one chain to a capable robot. Chains with fewer eligible robots are expanded first, with ties broken by criticality and chain length. A greedy solution initializes the incumbent $(T_{\mathrm{inc}},D_{\mathrm{inc}})$, and complete assignments are compared using~\eqref{eq:assignment_objective}. Using the straight-line navigation time $ \underline{\tau}_{\mathrm{nav}}(\mathbf{z},\mathbf{z}') = \|\mathbf{z}-\mathbf{z}'\|_2/\nu \le \tau_{\mathrm{nav}}(\mathbf{z},\mathbf{z}')$, where $\tau_{\mathrm{nav}}$ is the shortest-path travel time, the makespan bound 
\begin{equation} 
\mathrm{LB}_T = \max\bigl\{ \mathrm{LB}_{\mathrm{DAG}}, \mathrm{LB}_{\mathrm{load}}, \mathrm{LB}_{\mathrm{prefix}} \bigr\} \label{eq:makespan_lb} 
\end{equation} 
combines three lower bounds: a DAG bound using optimistic durations for unassigned tasks, a robot-load bound, and the exact makespan of the longest prefix of the fixed topological order whose tasks have all been assigned. An analogous lower bound $\mathrm{LB}_D$ is maintained for travel distance. A partial assignment is pruned if $\mathrm{LB}_T>T_{\mathrm{inc}}$, or if $\mathrm{LB}_T=T_{\mathrm{inc}}$ and $\mathrm{LB}_D\ge D_{\mathrm{inc}}$.

These bounds are valid for every completion: assigning additional chains can only add tasks, travel, and precedence constraints; straight-line travel times never exceed path-based times; and every predecessor of a task in the assigned prefix also belongs to that prefix. Moreover, inserting a task between two assigned tasks of a robot replaces one travel leg with two and therefore cannot reduce travel distance by the triangle inequality. Consequently, pruning never removes a completion that is lexicographically better than the incumbent. Chain-BnB therefore returns an optimal solution of~\eqref{eq:assignment_objective} over $\Theta_{\mathrm{chain}}$. This solution is also optimal over $\Theta_{\mathrm{topo}}$ whenever an optimal configuration assigns every chain to a single robot.

\subsection{Dependency-Aware Parallel Execution}
\label{subsec:dispatch}

For robot $R_i$, let $v_i^{\mathrm{next}}(t)$ denote the first task in $\pi_{R_i}$ that is neither active nor completed. The task is \emph{ready} if all its predecessors in the task DAG have completed, i.e., $\Pred_G(v_i^{\mathrm{next}}(t)) \subseteq \mathcal{V}^{\mathrm{done}}(t)$, where $\mathcal{V}^{\mathrm{done}}(t)$ is the set of completed tasks. Robot $R_i$ begins navigating toward $v_i^{\mathrm{next}}(t)$ only when it is available and the task is ready, and it never skips tasks in $\pi_{R_i}$. This dispatch rule realizes the task-precedence edges $\mathcal{E}^{\mathrm{task}}_t$ and within-robot sequencing edges $\mathcal{E}^{\mathrm{seq}}_t$ in the event-triggered sense of Definition~\ref{def:event}, while allowing independent tasks assigned to different robots to proceed in parallel.

\section{Multi-branch Disjunctive Graph Search}
\label{sec:online}

Parallel execution inevitably brings robots into shared narrow passages, where their planned motions may conflict. MDGS resolves such conflicts online when the robots are about to interact. Throughout execution, it maintains the current execution graph $\mathcal{G}_t$ and selection $\sigma_t$, updating node durations $w_n$ and release times $\eta_n$ from the observed state. When a conflict is detected, MDGS solves Problem~\ref{prob:runtime} using the two-stage procedure of Algorithm~\ref{alg:online_conflict}. A bounded search first generates the candidate branches of the branching execution graph $\mathcal{G}_t^\vee$ (Sections~\ref{subsec:conflict_detection} and~\ref{subsec:repair_space}). Each branch is then evaluated by the longest path of its execution graph, which predicts the remaining mission makespan (Section~\ref{subsec:maxplus_evaluation}), and the branch with the smallest score is committed (Section~\ref{subsec:online_complexity}).

\begin{algorithm}[!t]
\footnotesize
\caption{MDGS: Multi-branch Disjunctive Graph Search}
\label{alg:online_conflict}
\begin{algorithmic}[1]
\Require $X_t$, $\mathcal{G}_t$, $\sigma_t$; parameters $B$, $L$, $K$, $\tau_{\mathrm{hor}}$, $\lambda_{\tau}$, $\lambda_{\xi}$, $\tau_{\mathrm{ref}}$, $\xi_{\mathrm{ref}}$
\Ensure Committed branch or unresolved status per group
\State Detect conflicts and form groups $\{\mathcal{R}_c\}$
\ForAll{active conflict groups $\mathcal{R}_c$}
    \State Compute $F_n^0$, $T^0$, and $\hat D_0$ without the pairs of $\mathcal{R}_c$; $\mathcal{U}_c^B\gets\emptyset$
    \ForAll{$R_h\in\mathcal{R}_c^{\mathrm{pri}}$} \Comment{generation (S1)}
        \State Orient by $\mathcal{H}(R_h)$; add re-orientation and rerouting branches
        \Repeat
            \State Expand the deepest open state in increasing $C_{\mathrm{clear}}$
            \State Keep the top-$K$ $\mathbf{z}^{\mathrm{clr}}$, insert nodes~\eqref{eq:insert}, add $\mathcal{R}^{\mathrm{en}}$ as blockers
            \State Add complete states to $\mathcal{U}_c^B$
        \Until{$B$ expansions, $L$ branches, or no open state}
    \EndFor
    \ForAll{$u_k\in\mathcal{U}_c^B$} \Comment{evaluation (S2)--(S3)}
        \State Orient new pairs by~\eqref{eq:rank_orient}; update $\hat T(u_k)$, $\Delta D(u_k)$ incrementally
    \EndFor
    \If{all $\hat T(u_k)=+\infty$} report unresolved; \textbf{continue}
    \EndIf
    \State Commit $u_c^\star$ of~\eqref{eq:runtime_objective} and execute it event-triggered
\EndFor
\end{algorithmic}
\end{algorithm}

\subsection{Conflict Detection and Priority Hypotheses}
\label{subsec:conflict_detection}

Two robots \emph{conflict} if they are in contact or would come within $\epsilon_i+\epsilon_j$ during their next simultaneous step. The connected components of the resulting conflict graph define the active conflict groups $\mathcal{R}_c$. Independently of MDGS, a step is executed only if the swept separation between every pair of simultaneously moving robots remains at least $\epsilon_i+\epsilon_j$. This \emph{per-step guard} prevents collisions outside the critical sections of an active event and triggers new conflict events when required. MDGS modifies only the activity chains of robots in $\mathcal{R}_c$, treating the predicted motions of all other robots as fixed constraints. In the running example, $R_1$ and $R_2$ meet head-on in corridor $Z$ (Fig.~\ref{fig:execgraph}(a)), forming the conflict group $\mathcal{R}_c=\{R_1,R_2\}$. Their initial motion nodes, $m_1^1$ and $m_2^1$, form a disjunctive pair, but neither orientation is realizable because both robots are already inside $Z$ and neither can wait outside it (Fig.~\ref{fig:execgraph}(b)). Thus, simply changing passing orders, as in classical disjunctive-graph coordination, is insufficient; MDGS must also modify motion activities.

To resolve a conflict, MDGS first considers alternative priority hypotheses. Let $\mathcal{R}_c^{\mathrm{pri}}\subseteq\mathcal{R}_c$ be the robots currently moving toward their next task. Each robot $R_h\in\mathcal{R}_c^{\mathrm{pri}}$ defines a hypothesis $\mathcal{H}(R_h)$ under which every conflicting pair involving $R_h$ is oriented with $R_h$ first. The remaining robots on its route are treated as \emph{blockers} that must be cleared. Each hypothesis defines the root of a search tree (Fig.~\ref{fig:tree}), and the branches of all trees are compared using~\eqref{eq:runtime_objective}. Unlike a fixed priority rule, the selected priority hypothesis is itself chosen according to the predicted remaining mission makespan.

\subsection{Bounded Branch Generation}
\label{subsec:repair_space}

Under a priority hypothesis, a branch of $\mathcal{G}_t^\vee$ is a complete intervention 
\begin{equation} 
u_k= \bigl( \mathcal{M}^{\mathrm{pre}}_k, \gamma^{\mathrm{prog}}_k, \Gamma^{\mathrm{post}}_k \bigr), 
\label{eq:repair_structure} 
\end{equation} 
whose three components correspond to the edits of Definition~\ref{def:branching}. The protected passage $\gamma^{\mathrm{prog}}_k$ of $R_h$ \emph{orients} all conflicting pairs involving $R_h$ in its favor. The clearance sequence \begin{equation} 
\mathcal{M}^{\mathrm{pre}}_k = [\mu_{k,1},\ldots,\mu_{k,M_k}], \qquad \mu_{k,i} = \bigl( R_{k,i}, \gamma^{\mathrm{clr}}_{k,i}, \mathbf{z}^{\mathrm{clr}}_{k,i} \bigr), \label{eq:clearance_sequence} 
\end{equation} 
\emph{inserts} the motions needed to clear that passage. Each maneuver $\mu_{k,i}$ moves blocker $R_{k,i}$ along a clearance path $\gamma^{\mathrm{clr}}_{k,i}$ to a temporary configuration $\mathbf{z}^{\mathrm{clr}}_{k,i}$, adding a clearance node and, if the robot has remaining activities, a return node to its activity chain. Finally, the continuations $\Gamma^{\mathrm{post}}_k$ \emph{replace} the remaining motion chains of displaced robots with new paths to their goals, while robots without remaining activities stay at their clearance configurations. When $M_k=0$, a branch reduces either to reorienting pairs alone, corresponding to waiting, or to replacing the path of a single robot, corresponding to rerouting.

MDGS constructs $\mathcal{M}^{\mathrm{pre}}_k$ incrementally, one clearance maneuver at a time. Each blocker is moved to a temporary configuration, and any robot obstructing that move is cleared recursively, allowing multi-robot clearance maneuvers to emerge naturally. Expanding a search state consists of three steps. First, MDGS generates candidate clearance configurations $\mathbf{z}^{\mathrm{clr}}$ for the blocker, namely reachable cells that lie outside both the protected passage and the intervals currently held by other robots. To evaluate these candidates efficiently, a single Dijkstra shortest-path tree is computed per moving robot and shared across all of its candidates.
\begin{figure}[!t]
    \centering
    \includegraphics[width=0.9\linewidth]{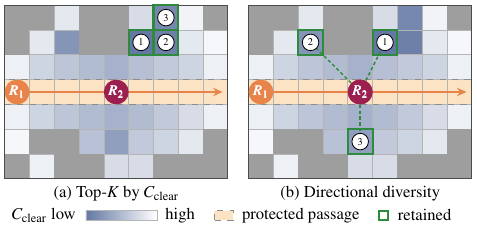}
    \caption{Top-$K$ selection ($K=3$) for blocker $R_2$, with cells shaded by $C_{\mathrm{clear}}$. (a) Ranking alone retains adjacent cells, yielding near-duplicate branches. (b) Directional diversity retains the best cell per direction.}
    \label{fig:topk}
\end{figure}
Second, each candidate is scored by the clearance cost 
\begin{equation} \footnotesize C_{\mathrm{clear}}(\mathbf{z}^{\mathrm{clr}}) = \lambda_{\tau} \frac{\tau_{\mathrm{clear}}(\mathbf{z}^{\mathrm{clr}})} {\tau_{\mathrm{ref}}} + \lambda_{\xi} \left( 1- \min\left\{ \frac{\xi_{\mathrm{clear}}(\mathbf{z}^{\mathrm{clr}})} {\xi_{\mathrm{ref}}}, 1 \right\} \right), 
\label{eq:clearance_cost} 
\end{equation} 
where $\tau_{\mathrm{clear}}$ is the time required to reach $\mathbf{z}^{\mathrm{clr}}$, including any waiting for robots that must first move aside, and $\xi_{\mathrm{clear}}$ is the resulting clearance margin. The constants $\tau_{\mathrm{ref}},\xi_{\mathrm{ref}}>0$ normalize the two terms, while the weights satisfy $\lambda_{\tau},\lambda_{\xi}\ge0$ and $\lambda_{\tau}+\lambda_{\xi}=1$. To maintain diversity, MDGS applies a \emph{top-$K$} selection strategy: it keeps the best candidate in each displacement direction and then retains the $K$ best directions (Fig.~\ref{fig:topk}). Third, each retained configuration $\mathbf{z}^{\mathrm{clr}}$ inserts a clearance node $c_i$ and a return node $r_i$ between the current and next activities $n^-$ and $n^+$ of blocker $R_i$. The within-robot precedence edges are updated as \begin{equation} \footnotesize \mathcal{E}^{\mathrm{seq},u_k}_t \leftarrow \bigl( \mathcal{E}^{\mathrm{seq},u_k}_t \setminus \{(n^-,n^+)\} \bigr) \cup \{ (n^-,c_i), (c_i,r_i), (r_i,n^+) \}, \label{eq:insert} \end{equation} thereby inserting the clearance maneuver into the robot's activity chain.

If $R_i$ has no remaining activities, only the edge $(n^-,c_i)$ is added. Because the clearance node $c_i$ introduces new critical sections, it may form new disjunctive pairs with blocks of other robots. Any pair involving a robot already inside its interval can be oriented only with that robot first. While the robot remains there, the opposite orientation would violate Definition~\ref{def:realizable}(ii). Such robots form the enabling set 
\begin{equation} 
\footnotesize \mathcal{R}^{\mathrm{en}}(c_i) = \Bigl\{ R_j\in\mathcal{R}\setminus\{R_i\} : \min_{x\in c_i} \|\mathbf{p}_i(x)-\mathbf{z}_j(t)\|_2 < \epsilon_i+\epsilon_j \Bigr\}, 
\label{eq:enabling} 
\end{equation} 
which is added to the current conflict group and provides the next blockers. A robot outside $\mathcal{R}_c$ is added only if it is idle. For each $R_j\in\mathcal{R}^{\mathrm{en}}(c_i)$, the three-step expansion procedure is repeated, and the resulting clearance node $c_j$ is linked by the edge $(c_j,c_i)$. Expansion terminates once $\mathcal{R}^{\mathrm{en}}=\varnothing$ and the protected passage is clear. The resulting edited graph is retained as a branch only if every displaced robot can still reach its goal. Repeated application of~\eqref{eq:insert} and~\eqref{eq:enabling} therefore produces a \emph{composed clearance}: a chain of clearance nodes connected by precedence edges $(c_j,c_i)$ that collectively frees the protected passage for the conflict group.

\begin{figure}[h]
    \centering
    \includegraphics[width=0.9\linewidth]{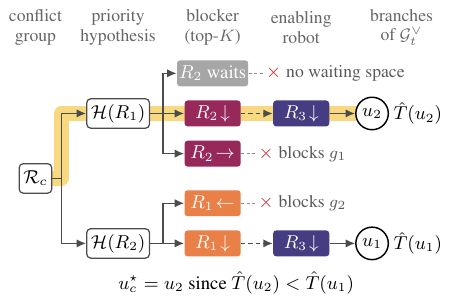}
    \caption{Search trees of MDGS for the running example of Fig.~\ref{fig:execgraph}. Dashed arrow: blocked clearance that is expanded for an enabling robot; $\times$: pruned candidate; highlighted: selected branch.}
    \label{fig:tree}
\end{figure}

In the running example (Fig.~\ref{fig:tree}), the only clearance of blocker $R_2$ under hypothesis $\mathcal{H}(R_1)$ that survives pruning is the pocket at $(2,3)$. This clearance yields $\mathcal{R}^{\mathrm{en}}(c_2)=\{R_3\}$, so $R_3$ becomes the next blocker and is moved downward, producing the composed clearance $u_2$ shown in Fig.~\ref{fig:execgraph}(c). In $u_2$, $R_2$ waits for $m_1^1$ in the pocket, outside its critical sections with $R_1$ but within its occupancy block of the section shared with $R_3$. Under $\mathcal{H}(R_2)$, the same procedure, with $R_1$ as the blocker, produces $u_1$. The search proceeds depth-first, expanding child states in increasing order of $C_{\mathrm{clear}}$. As a result, low-cost composed clearances involving multiple robots tend to be discovered early. A budget $B$ limits the number of node expansions and a limit $L$ the number of complete branches, both per hypothesis. Let $\mathcal{U}_c^{\mathcal{H}(R_h),B}(X_t)$ denote the branches generated under hypothesis $\mathcal{H}(R_h)$. The candidate set considered by Problem~\ref{prob:runtime} is \begin{equation} 
\mathcal{U}_c^B(X_t) = \bigcup_{R_h\in\mathcal{R}_c^{\mathrm{pri}}} \mathcal{U}_c^{\mathcal{H}(R_h),B}(X_t). \label{eq:bounded_repair_set} 
\end{equation}

The clearance cost $C_{\mathrm{clear}}$ and the parameters $K$, $B$, and $L$ affect only branch generation, not branch evaluation. Since search states are expanded in a fixed order, increasing $B$ can only add candidate branches until the limit $L$ is reached. Consequently, the best predicted makespan $\hat T(u_c^\star)$ is nonincreasing in $B$.

\begin{lemma}[Size of the candidate set]
\label{lem:branches}
Let $h_c=|\mathcal{R}_c^{\mathrm{pri}}|$. Then 
$|\mathcal{U}_c^B(X_t)| \le h_c\bigl(L+|\mathcal{R}_c|\bigr)$, where $\mathcal{R}_c$ denotes the conflict group after all enabling sets have been incorporated.
\end{lemma}

\begin{proof}
Under each hypothesis, the search retains at most $L$ complete branches. In addition, it generates at most one reorientation branch and one rerouting branch per robot in the final conflict group, contributing at most $|\mathcal{R}_c|$ further candidates. Multiplying by the number of hypotheses $h_c$ gives the stated bound.
\end{proof}

\subsection{Mission-Aware Evaluation}
\label{subsec:maxplus_evaluation}

\begin{figure}[h]
    \centering
    \includegraphics[width=0.97\linewidth]{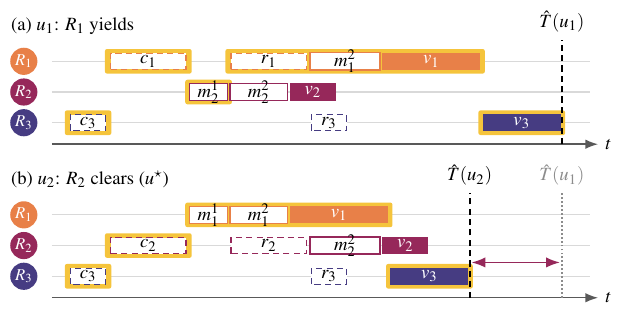}
    \caption{Predicted schedules of $u_1$, in which $R_1$ yields, and $u_2$, in which $R_2$ clears as in Fig.~\ref{fig:execgraph}. Dashed: inserted motions; outlined: planned motions; filled: tasks; highlighted: the cross-robot path that gives $\hat T(u_k)$.}
    \label{fig:eval}
\end{figure}

Branches with similar local maneuvers can have very different mission-level costs. In the running example (Fig.~\ref{fig:eval}), branch $u_1$ delays $R_1$, and this delay propagates through task $v_1$ to the downstream task $v_3$ of $R_3$. In contrast, the delay imposed on $R_2$ by $u_2$ is absorbed by slack and does not affect any downstream task. MDGS therefore evaluates each branch using the longest path of its execution graph. All times are measured relative to the current time $t$, and quantities associated with $\mathcal{G}_t^{u_k}$ carry superscript $k$.

Evaluation begins with a reference graph obtained from $\sigma_t$ by removing the pairs associated with the detected conflict. Its completion times $F_n^0=F_n(\sigma_t)$ and makespan $T^0$ are computed from~\eqref{eq:exec_timing}--\eqref{eq:makespan_lp}, and the remaining travel along the current paths gives $\hat D_0$. The value $T^0$ represents the makespan that would result if resolving the conflict incurred no cost. Consequently, $\hat T(u_k)-T^0$ measures the mission-level cost of branch $u_k$. Each branch is then completed according to assumption (S2). Every inserted or replaced motion node receives duration $\hat w_n^k$ equal to its path length divided by $\nu$, and release time $\hat\eta_n^k$ determined by the clearance order. The new pairs $\mathcal{P}^{\mathrm{new}}(u_k)$ are oriented by a fixed robot ranking $\omega_k(R)$ rather than by further search. Robots outside $\mathcal{R}_c$ and stationary robots are assigned rank $0$, the priority robot rank $1$, and displaced robots ranks $2,3,\ldots$ according to their order in the clearance sequence, with ties broken by nominal task start time. Each new pair is oriented according to 
\begin{equation} 
(b,b') \in \sigma^{u_k} \iff \omega_k\bigl(R(b)\bigr) < \omega_k\bigl(R(b')\bigr). 
\label{eq:rank_orient} 
\end{equation}

Rank $0$ preserves the motions of robots outside the conflict group, while the remaining ranks follow the order in which the branch was constructed. Consequently, \eqref{eq:rank_orient} keeps the intervention local and avoids additional search. MARCO evaluates the resulting orientation using a space-time reservation table. The trajectories of robots in $\mathcal{R}_c$ are checked against the reservations of all other robots using time-dependent swept-footprint collision tests. If a motion is blocked by multiple robots, its start time is delayed until all blocking reservations have cleared, corresponding to the maximum operation in~\eqref{eq:exec_timing}. In the example of Fig.~\ref{fig:eval}, this places $r_2$ after $m_1^1$ and $r_3$ after $r_2$. Because newly oriented pairs can alter arrival times and thereby change rank ties, the orientation procedure is repeated until the ranks stabilize, which occurs after at most two iterations.
Following (S3), MDGS orients only the pairs that arise within a horizon of $\tau_{\mathrm{hor}}$ after the clearance sequence and within the next two tasks of each robot. Later conflicts are deferred to future conflict events. The longest-path evaluation itself is not truncated: completion times $\hat F_n^k$ are computed by~\eqref{eq:exec_timing} over all remaining nodes, and
\begin{equation}
\hat T(u_k)=
\begin{cases}
\max_{n\in\mathcal{N}_t^{u_k}}\hat F_n^k, & \sigma^{u_k} \text{ realizable},\\
+\infty, & \text{otherwise}.
\end{cases}
\label{eq:remaining_makespan}
\end{equation}

Thus, the horizon limits which \emph{conflicts} are anticipated, not how far delays are propagated through the mission. Realizability is verified by replaying the branch on the reservation table; a branch whose replay stalls or produces a collision is deemed unrealizable. For a realizable branch that orients only the detected pair $\{(b_k,b'_k),(b'_k,b_k)\}$, Corollary~\ref{cor:order} yields the score directly:
\begin{equation}
\hat T(u_k)=T^0+\pos{\delta_{b'_k}-s^0_{\mathrm{first}(b'_k)}},
\label{eq:order_score}
\end{equation}
where $b'_k$ is the waiting block under $u_k$ and $\delta_{b'_k}$ is the corresponding waiting time~\eqref{eq:order_cost}. MDGS therefore minimizes delay \emph{in excess of slack}.

Evaluation is incremental because each branch modifies only a small portion of the graph. Let $\mathcal{N}^{\mathrm{chg}}_k$ denote the nodes whose durations, release times, or incoming edges change under $u_k$, namely inserted or replaced motion nodes and the heads of added, removed, or reoriented edges. Define
\begin{equation}
\mathcal{N}^{\mathrm{aff}}_k=\mathcal{N}^{\mathrm{chg}}_k\cup\Desc\bigl(\mathcal{N}^{\mathrm{chg}}_k\bigr),
\label{eq:affected_tasks}
\end{equation}
where $\Desc(\cdot)$ denotes descendants in $\mathcal{G}_t^{u_k}(\sigma^{u_k})$. In Fig.~\ref{fig:execgraph}(c), the inserted nodes and $m_1^1$, which acquires an incoming edge from $c_2$, belong to $\mathcal{N}^{\mathrm{chg}}_k$, while nodes such as $m_1^2$, $v_1$, and $v_3$ belong to $\mathcal{N}^{\mathrm{aff}}_k$. Lemma~\ref{lem:locality} shows that only nodes in $\mathcal{N}^{\mathrm{aff}}_k$ must be re-evaluated.

\begin{lemma}[Locality of evaluation]
\label{lem:locality}
If $\mathcal{G}_t^{u_k}(\sigma^{u_k})$ is acyclic, then $\hat F_n^k=F_n^0$ for every $n\in\mathcal{N}^{u_k}_t\setminus\mathcal{N}^{\mathrm{aff}}_k$.
\end{lemma}

\begin{proof}
We proceed by induction in a topological order of $\mathcal{G}_t^{u_k}(\sigma^{u_k})$. Let $n\notin\mathcal{N}_k^{\mathrm{aff}}$. By definition, $n$ is unchanged: it is not inserted, and its duration, release time, and incoming edges are identical to those in the reference graph. Moreover, none of its predecessors is affected, since otherwise $n$ would be a descendant of a changed node and hence belong to $\mathcal{N}_k^{\mathrm{aff}}$. By the induction hypothesis, all predecessors retain their completion times. Eq.~\eqref{eq:exec_timing} therefore yields $\hat F_n^k=F_n^0$.
\end{proof}

Consequently, apart from trajectory prediction, evaluating a branch requires only $O(|\mathcal{N}_k^{\mathrm{aff}}|+|\mathcal{E}_k^{\mathrm{aff}}|)$ time, where $\mathcal{E}_k^{\mathrm{aff}}$ is the set of edges entering affected nodes.

\subsection{Branch Selection, Guarantees, and Complexity}
\label{subsec:online_complexity}

MDGS selects $u_c^\star$ by exact lexicographic comparison under~\eqref{eq:runtime_objective}, breaking any remaining ties by the total predicted delay of the remaining tasks. In the running example, $u_2$ is preferred because $\hat T(u_2)<\hat T(u_1)$. The selected branch is committed by replacing $(\mathcal{G}_t,\sigma_t)$ with $(\mathcal{G}_t^{u_c^\star},\sigma^{u_c^\star})$ and executing the resulting graph in an event-triggered manner under the per-step guard. Pairs beyond the prediction horizon remain unoriented and are resolved at later conflict events, which the guard triggers before contact can occur. As an optimization, the priority robot may be released before a clearance maneuver has completed if a timed look-ahead confirms that its route is collision-free. Such early releases are not covered by Theorem~\ref{thm:safety} and instead rely on the protection provided by the per-step guard.

\begin{proposition}[Properties of the committed branch]
\label{prop:committed}
Assume that $\mathcal{U}_c^B(X_t)$ contains at least one branch with finite $\hat T$. Then the committed branch $u_c^\star$ satisfies the following properties.
\begin{itemize}
\item[(i)] 
The selection $\sigma^{u_c^\star}$ is realizable. Consequently, if no early releases are used, Theorem~\ref{thm:safety} guarantees that the robots of $\mathcal{R}_c$ neither collide on the activities of the committed branch nor become involved in a circular wait, regardless of finite execution delays.
\item[(ii)] 
The predicted makespan is minimal over the candidate set: $\hat T(u_c^\star)\le \hat T(u)$ for every $u\in\mathcal{U}_c^B(X_t)$. In particular, this holds for any branch selected by a motion-only policy.
\item[(iii)] 
Suppose that the prediction horizon covers all remaining pairs, no other conflict group is resolved concurrently, no early releases are used, and execution follows Assumption~\ref{as:nominal}. Then $\hat T(u_c^\star)$ equals the realized remaining makespan and is minimal over $\mathcal{U}_c^B(X_t)$.
\end{itemize}
\end{proposition}

\begin{proof}
(i) 
By~\eqref{eq:remaining_makespan}, every branch whose selection is not realizable receives $\hat T=+\infty$. Since $\mathcal{U}_c^B(X_t)$ contains at least one branch with finite $\hat T$, the committed branch $u_c^\star$ must have a realizable selection. The safety and progress guarantees then follow directly from Theorem~\ref{thm:safety}. (ii) 
The claim follows immediately from the lexicographic minimization in~\eqref{eq:runtime_objective}.
(iii) 
If the horizon covers all remaining pairs and no other conflict group modifies the graph, no further conflict event can change the committed branch. Under Assumption~\ref{as:nominal} and without early releases, event-triggered execution realizes the earliest schedule of Lemma~\ref{lem:selection}. Hence, the realized remaining makespan equals $\hat T(u_c^\star)$. Minimality over $\mathcal{U}_c^B(X_t)$ follows from (ii).
\end{proof}
Proposition~\ref{prop:committed}(ii) is a local guarantee: it concerns the predicted makespan at a single conflict event. Because MDGS resolves conflicts sequentially and considers only a finite horizon, it does not imply a smaller realized mission makespan than that obtained by another policy. The restrictions (S1)--(S3) preclude global optimality for Problem~\ref{prob:ideal}, and liveness is not guaranteed, since the bounded search may fail to find a realizable branch and repeated conflict resolutions are not proven free of livelock. If no realizable branch is found before the search budget is exhausted, MDGS reports the conflict as unresolved and the involved robots remain stationary under the protection of the per-step guard.

Excluding pairwise conflict detection among active robots, a coordination cycle requires $O(h_cB)$ search expansions. Each expansion is dominated by a shortest-path search for every moving robot. In addition, each branch in $\mathcal{U}_c^B(X_t)$ incurs one trajectory prediction and one incremental longest-path update over the affected nodes identified by Lemma~\ref{lem:locality}. By Lemma~\ref{lem:branches}, at most $|\mathcal{U}_c^B(X_t)|$ branches are evaluated. For a fixed conflict group, the overall complexity is therefore linear in the search budget $B$, the branch limit $L$, and the number of priority hypotheses $h_c$. The cost depends on the size of the conflict group and the descendants of its modified nodes, rather than on the size of the entire robot team.

\section{Experimental Evaluation}
\label{sec:experiments}

\subsection{Experimental Setup}
\label{subsec:experimental_setup}
\begin{figure}[!h]
    \centering
    \includegraphics[width=\columnwidth]{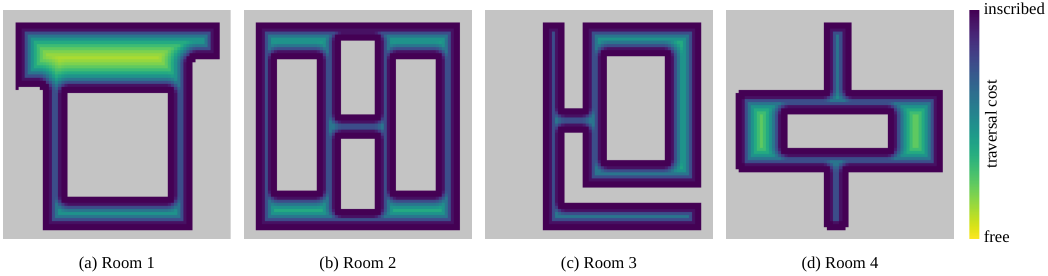}
    \caption{Costmaps of the four $3.75\times3.75$\,m evaluation rooms. Color encodes traversal cost, from light for free cells to dark for inscribed cells.}
    \label{fig:standalone_maps}
\end{figure}

\textit{Implementation details.} 
Robots are modeled as discs of radius $\epsilon_i=0.14\,\mathrm{m}$ moving at speed $\nu=0.4\,\mathrm{m/s}$ on a $0.05\,\mathrm{m}$ grid, with swept-footprint collision checks. MARCO uses $B=64$, $L=12$, $K=5$, $\tau_{\mathrm{hor}}=5$\,s, and the clearance-cost weights $\lambda_{\tau}=0.8$ and $\lambda_{\xi}=0.2$ in~\eqref{eq:clearance_cost}. The terms are normalized by one robot diameter, with $\xi_{\mathrm{ref}}=2\epsilon_i=0.28\,\mathrm{m}$ and $\tau_{\mathrm{ref}}=2\epsilon_i/\nu=0.7$\,s. All experiments run in Python~3.10 on an Intel Core i5-13500HX CPU with 16\,GB of RAM.

\begin{figure}[!t]
    \centering
    \begin{minipage}[b]{0.5\columnwidth}\centering
        \includegraphics[width=\linewidth]{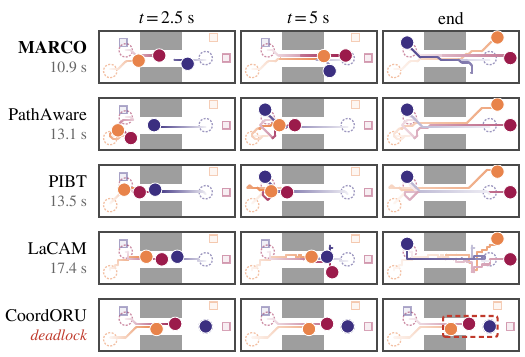}\\[-1pt]
    \end{minipage}\hfill
    \begin{minipage}[b]{0.5\columnwidth}\centering
        \includegraphics[width=\linewidth]{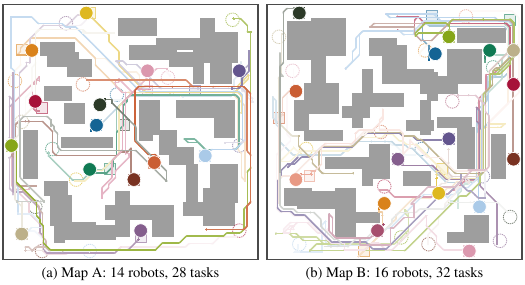}\\[-1pt]
    \end{minipage}
    \caption{Qualitative results. (Left) Three robots crossing one narrow passage at $t=2.5$\,s, $5$\,s, and the end, where $R_1$ has the longest remaining task chain. (Right) Final states of the two dense missions, which only MARCO completes.}
    \label{fig:baselines}
\end{figure}

\textit{Datasets.} 
Four indoor environments, Room~1--Room~4, each measuring $3.75\times3.75\,\mathrm{m}$ and discretized at $0.05\,\mathrm{m}$ resolution, are shown in Fig.~\ref{fig:standalone_maps}. Most passages admit only one robot at a time. The \emph{controlled} dataset contains five hand-designed missions per room (20 total), involving two to six robots and conflicts with different downstream consequences. Tasks include pick-and-place operations, refrigerator and sink use, and washing, with durations of 1 or 2\,s. The \emph{randomized} dataset contains 13 missions per room (52 total), in which two or three robots transport randomly placed objects from random start locations to fixed destinations. Two additional \emph{dense} missions with 14 and 16 robots (Fig.~\ref{fig:baselines}(b)) are generated on larger maps using a random conflict generator.

\textit{Metrics.} 
The success rate (SR) is the fraction of missions that complete all tasks within 300\,s of both simulated time and computation and pass the safety validation. The makespan $T$ is the completion time of the final task, and travel is the total distance traveled by all robots. Computation time is the sum of all online conflict-resolution calls, or the solver time of offline baselines, excluding the shared offline assignment stage and without advancing the synchronous simulation. For mission $i$, the lower bound $\mathrm{LB}_i$ is the time required by the busiest robot to execute its assigned tasks alone, ignoring all inter-robot interactions. The solution-quality gap (SQG), $\frac{T_i-\mathrm{LB}_i}{\mathrm{LB}_i}\times100\%$, therefore upper-bounds the gap to the optimal makespan under the same task assignment. The success-weighted efficiency $E=\frac{1}{N}\sum_{i=1}^{N}\chi_i\,\frac{\mathrm{LB}_i}{T_i}\in[0,1]$, where $\chi_i\in\{0,1\}$ indicates mission success, assigns zero contribution to failed missions. The paired difference $\Delta T$ averages $T_i^{b}-T_i^{\mathrm{MARCO}}$ over missions solved by both MARCO and baseline $b$, so $\Delta T>0$ favors MARCO. Relative improvements are reported with respect to the baseline makespan. Because $T$, travel, computation time, and SQG are averaged only over solved missions, potentially favoring methods that fail on difficult instances, we focus primarily on SR and $E$ (Table~\ref{tab:external_main}) and secondarily on $\Delta T$.

\subsection{Mission-Aware Conflict Resolution}
\label{subsec:coordination_eval}

\begin{table*}[!t]
\centering
\caption{Comparison with external baselines per room. Bold: best; underlined: second best, per room and dataset, with SQG, $T$, travel, and computation marked only among the methods that solve every mission; --: no solved mission.}
\label{tab:external_main}
\footnotesize
\setlength{\tabcolsep}{2pt}
\begin{tabular*}{\textwidth}{@{\extracolsep{\fill}}cl*{12}{c}@{}}
\toprule
 & & \multicolumn{6}{c}{Controlled (20 missions)} & \multicolumn{6}{c}{Randomized (52 missions)} \\
\cmidrule(lr){3-8}\cmidrule(l){9-14}
Scene & Method & SR (\%)$\uparrow$ & $E$$\uparrow$ & SQG (\%)$\downarrow$ & $T$ (s)$\downarrow$ & Travel (m)$\downarrow$ & Comp. (s)$\downarrow$ & SR (\%)$\uparrow$ & $E$$\uparrow$ & SQG (\%)$\downarrow$ & $T$ (s)$\downarrow$ & Travel (m)$\downarrow$ & Comp. (s)$\downarrow$ \\
\midrule
\multirow{6}{*}{Room 1} & PathAware~\cite{keskin2024decentralized} & 60 & 0.450 & 34.9 & 24.08 & 7.27 & 1.594 & 69 & 0.616 & 14.1 & 27.72 & 15.98 & 0.125 \\
 & CoordORU~\cite{mannucci2021provably} & 60 & 0.335 & 133.6 & 27.41 & 11.70 & 0.058 & \underline{85} & 0.705 & 25.6 & 32.10 & 17.59 & 0.153 \\
 & PIBT~\cite{okumura2022pibt} & \underline{80} & 0.573 & 48.8 & 24.17 & 10.29 & 0.059 & \textbf{100} & \textbf{0.871} & \underline{16.7} & \textbf{29.84} & \underline{18.38} & \textbf{0.066} \\
 & LaCAM~\cite{okumura2023lacam} & \textbf{100} & \underline{0.733} & \underline{42.9} & \underline{22.72} & \underline{9.10} & \textbf{0.126} & \textbf{100} & 0.788 & 31.1 & 33.60 & 20.82 & 0.411 \\
 & CCBS~\cite{andreychuk2022ccbs} & 0 & 0.000 & -- & -- & -- & -- & 77 & 0.681 & 14.6 & 27.91 & 16.25 & 0.786 \\
 & MARCO (Ours) & \textbf{100} & \textbf{0.816} & \textbf{24.2} & \textbf{19.66} & \textbf{6.62} & \underline{0.286} & \textbf{100} & \underline{0.869} & \textbf{16.6} & \underline{29.89} & \textbf{18.25} & \underline{0.112} \\
\midrule
\multirow{6}{*}{Room 2} & PathAware~\cite{keskin2024decentralized} & 60 & 0.396 & 64.4 & 20.54 & 6.52 & 0.271 & 77 & 0.709 & 9.0 & 33.90 & 19.13 & 0.207 \\
 & CoordORU~\cite{mannucci2021provably} & 60 & 0.428 & 44.9 & 18.71 & 7.31 & 0.030 & \underline{92} & 0.746 & 26.8 & 39.72 & 22.73 & 0.138 \\
 & PIBT~\cite{okumura2022pibt} & \underline{80} & 0.601 & 47.3 & 17.06 & 6.04 & 0.045 & \textbf{100} & \underline{0.895} & \underline{12.8} & \underline{36.12} & \underline{21.61} & \textbf{0.064} \\
 & LaCAM~\cite{okumura2023lacam} & \textbf{100} & \underline{0.675} & \underline{61.0} & \underline{16.75} & \underline{7.58} & \underline{0.595} & \textbf{100} & 0.821 & 23.0 & 39.39 & 24.57 & 0.197 \\
 & CCBS~\cite{andreychuk2022ccbs} & 20 & 0.192 & 4.2 & 11.01 & 5.09 & 0.857 & 54 & 0.488 & 11.3 & 36.61 & 20.44 & 10.204 \\
 & MARCO (Ours) & \textbf{100} & \textbf{0.716} & \textbf{53.3} & \textbf{15.72} & \textbf{6.44} & \textbf{0.374} & \textbf{100} & \textbf{0.899} & \textbf{12.2} & \textbf{35.90} & \textbf{21.57} & \underline{0.123} \\
\midrule
\multirow{6}{*}{Room 3} & PathAware~\cite{keskin2024decentralized} & 40 & 0.359 & 12.5 & 21.62 & 6.60 & 0.212 & 62 & 0.541 & 17.4 & 39.57 & 22.01 & 0.141 \\
 & CoordORU~\cite{mannucci2021provably} & 40 & 0.268 & 78.2 & 18.76 & 8.53 & 0.030 & 31 & 0.263 & 21.1 & 40.82 & 20.25 & 0.154 \\
 & PIBT~\cite{okumura2022pibt} & \underline{80} & 0.678 & 19.6 & 16.81 & 7.89 & 0.045 & 77 & 0.644 & 23.2 & 41.94 & 24.39 & 0.055 \\
 & LaCAM~\cite{okumura2023lacam} & \textbf{100} & \underline{0.747} & \underline{35.7} & \underline{21.35} & \underline{8.78} & \textbf{0.109} & \underline{85} & \underline{0.668} & 30.4 & 45.42 & 27.31 & 3.337 \\
 & CCBS~\cite{andreychuk2022ccbs} & 20 & 0.181 & 10.4 & 9.06 & 4.60 & 56.568 & 46 & 0.413 & 15.2 & 36.58 & 20.55 & 1.587 \\
 & MARCO (Ours) & \textbf{100} & \textbf{0.860} & \textbf{17.5} & \textbf{18.14} & \textbf{6.42} & \underline{0.310} & \textbf{100} & \textbf{0.830} & \textbf{25.3} & \textbf{44.91} & \textbf{26.49} & \textbf{0.236} \\
\midrule
\multirow{6}{*}{Room 4} & PathAware~\cite{keskin2024decentralized} & 40 & 0.337 & 22.9 & 25.81 & 8.45 & 54.058 & 62 & 0.525 & 18.7 & 26.14 & 13.59 & 6.183 \\
 & CoordORU~\cite{mannucci2021provably} & 20 & 0.162 & 23.7 & 20.78 & 7.10 & 0.015 & 62 & 0.461 & 38.3 & 30.80 & 16.69 & 0.151 \\
 & PIBT~\cite{okumura2022pibt} & \underline{80} & 0.654 & 31.1 & 20.09 & 10.42 & 0.040 & \underline{85} & \underline{0.724} & 19.7 & 27.87 & 15.95 & 0.044 \\
 & LaCAM~\cite{okumura2023lacam} & \textbf{100} & \underline{0.746} & \underline{45.9} & \underline{20.27} & \underline{12.81} & \underline{0.509} & 77 & 0.592 & 33.4 & 31.24 & 18.07 & 0.035 \\
 & CCBS~\cite{andreychuk2022ccbs} & 0 & 0.000 & -- & -- & -- & -- & 31 & 0.291 & 5.9 & 24.48 & 12.88 & 0.075 \\
 & MARCO (Ours) & \textbf{100} & \textbf{0.900} & \textbf{11.9} & \textbf{16.37} & \textbf{7.94} & \textbf{0.294} & \textbf{100} & \textbf{0.873} & \textbf{19.3} & \textbf{26.40} & \textbf{15.22} & \textbf{0.141} \\
\midrule
\multirow{6}{*}{All} & PathAware~\cite{keskin2024decentralized} & 50 & 0.386 & 36.9 & 22.87 & 7.15 & 11.414 & 67 & 0.598 & 14.4 & 31.83 & 17.71 & 1.537 \\
 & CoordORU~\cite{mannucci2021provably} & 45 & 0.298 & 79.5 & 21.85 & 9.02 & 0.038 & 67 & 0.544 & 28.4 & 35.41 & 19.45 & 0.147 \\
 & PIBT~\cite{okumura2022pibt} & \underline{80} & 0.627 & 36.7 & 19.53 & 8.66 & 0.047 & \underline{90} & \underline{0.783} & 17.7 & 33.69 & 19.99 & 0.058 \\
 & LaCAM~\cite{okumura2023lacam} & \textbf{100} & \underline{0.725} & \underline{46.4} & \underline{20.27} & \underline{9.57} & \underline{0.335} & \underline{90} & 0.717 & 29.2 & 37.47 & 22.79 & 0.957 \\
 & CCBS~\cite{andreychuk2022ccbs} & 10 & 0.093 & 7.3 & 10.03 & 4.84 & 28.712 & 52 & 0.468 & 12.6 & 31.58 & 17.79 & 3.300 \\
 & MARCO (Ours) & \textbf{100} & \textbf{0.823} & \textbf{26.7} & \textbf{17.47} & \textbf{6.86} & \textbf{0.316} & \textbf{100} & \textbf{0.868} & \textbf{18.4} & \textbf{34.28} & \textbf{20.38} & \textbf{0.153} \\
\bottomrule
\end{tabular*}
\end{table*}

\begin{figure}[!t]
    \centering
    \includegraphics[width=\linewidth]{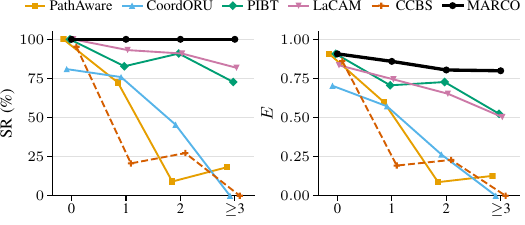}
    \caption{Success rate (left) and success-weighted efficiency $E$ (right) versus the number of conflicts in the interaction-free plan, pooled over both datasets. The four groups contain 21, 29, 11, and 11 missions.}
    \label{fig:difficulty}
\end{figure}

\subsubsection{Comparison with External Baselines}
\label{sec:baselines}

We compare MARCO with five external baselines. To isolate the effect of conflict resolution, all methods use the same task assignment, task order, and dispatch rule. The baselines are adapted only as needed to the common motion and collision model. Unlike MARCO, they do not account for the remaining task DAG or the durations of downstream tasks when resolving conflicts. PathAware~\cite{keskin2024decentralized} resolves conflicts online through a decentralized token-based protocol, CoordORU~\cite{mannucci2021provably} through precedence constraints over critical sections, and priority inheritance with backtracking (PIBT)~\cite{okumura2022pibt} via one-step-ahead motion planning. The search-based methods LaCAM~\cite{okumura2023lacam} and continuous-time CBS (CCBS)~\cite{andreychuk2022ccbs} are replanned at mission start and after every task completion. LaCAM searches over joint robot configurations, whereas CCBS performs conflict-based search with a makespan objective. Because LaCAM assumes synchronized unit-time actions, it is evaluated on a 4-connected grid. All other methods use the same 8-connected graph as MARCO. Finally, every generated plan is replayed in MARCO's execution engine to verify collision-free execution.

As shown in Table~\ref{tab:external_main}, MARCO is the only method that solves every mission, including the dense scenarios of Fig.~\ref{fig:baselines}(b), and achieves the highest overall efficiency, with $E=0.823$ on the controlled dataset and $E=0.868$ on the randomized dataset. CoordORU cannot relocate parked robots and therefore leaves some passages permanently blocked. PIBT, which reasons only one step ahead, can enter deadlocks or livelocks, while the pairwise negotiations of PathAware may fail to converge in multi-robot interactions. For the search-based planners, repeated replanning exceeds the computation limit on most controlled missions and roughly half of the randomized missions for CCBS, and on a small number of randomized missions for LaCAM. MARCO avoids these failure modes by restricting search to the active conflict group while allowing composed clearances involving multiple robots. As a result, it solves all mission categories, whereas the performance of the baselines deteriorates as conflict density increases (Fig.~\ref{fig:difficulty}).

Pooled across all rooms and restricted to the missions solved by each baseline, MARCO achieves lower makespans than PathAware, CoordORU, PIBT, and LaCAM on both datasets. The largest improvement is over CoordORU, with $\Delta T=6.45$\,s on the controlled dataset, reflecting that its distance-based heuristic does not account for which robot's delay propagates to downstream tasks. In the narrow-passage example of Fig.~\ref{fig:baselines}(a), MARCO gives priority to $R_1$, whose remaining task chain dominates the mission makespan, and completes the mission in 10.9\,s. PathAware and PIBT instead prioritize $R_3$, yielding makespans of 13.1\,s and 13.5\,s, respectively. Compared with CCBS, MARCO achieves similar makespans, finishing 0.19\,s earlier on the controlled dataset and 0.07\,s later on the randomized dataset. However, CCBS requires 22--91 times more computation per mission because it repeatedly replans at the mission level.

In terms of computation, CoordORU and PIBT are faster than MARCO but ignore downstream task dependencies. PathAware requires 11.4\,s and 1.5\,s per mission on the controlled and randomized datasets, respectively, compared with 0.32\,s and 0.15\,s for MARCO. MARCO's travel distance remains comparable to that of the baselines because clearance maneuvers are accepted only when their additional motion is justified by a reduction in mission completion time.
\subsubsection{Comparison with Local Heuristics}
\label{sec:ablation}

\begin{table}[!t]
\centering
\caption{Comparison with local selection rules over all missions. Ctrl.: controlled dataset (20 missions); Rand.: randomized dataset (52 missions).}
\label{tab:intervention_ablation}
\footnotesize
\setlength{\tabcolsep}{3pt}
\begin{tabular*}{\columnwidth}{@{\extracolsep{\fill}}l*{6}{c}@{}}
\toprule
 & \multicolumn{2}{c}{Makespan (s)$\downarrow$} & \multicolumn{2}{c}{Travel (m)$\downarrow$} & \multicolumn{2}{c}{Comp. (s)$\downarrow$} \\
\cmidrule(lr){2-3}\cmidrule(lr){4-5}\cmidrule(l){6-7}
Method & Ctrl. & Rand. & Ctrl. & Rand. & Ctrl. & Rand. \\
\midrule
Reroute-Only & 22.69 & 32.52 & 8.91 & 18.22 & 0.005 & 0.003 \\
Local (Delay) & 19.64 & 34.93 & 7.13 & \underline{20.32} & \textbf{0.169} & 0.130 \\
Local (Distance) & 19.19 & 34.83 & \textbf{6.60} & \textbf{20.19} & \underline{0.208} & \underline{0.122} \\
Downstream-Priority & \underline{18.98} & \underline{34.81} & 7.32 & 20.45 & 0.220 & \textbf{0.119} \\
MARCO (Ours) & \textbf{17.47} & \textbf{34.28} & \underline{6.86} & 20.38 & 0.316 & 0.153 \\
\bottomrule
\end{tabular*}
\end{table}

To isolate the effect of the selection criterion, we compare MARCO with three policies that use the same candidate generator. They rank interventions by additional travel (Local~(Distance)), immediate resolution delay (Local~(Delay)), or a fixed downstream criticality measure (Downstream-Priority). We also include Reroute-Only, which resolves conflicts by replanning the blocked robot with A$^*$ (Table~\ref{tab:intervention_ablation}).

MARCO and the three alternative selection policies solve every mission, but MARCO achieves the lowest makespan on both datasets. On the controlled dataset, it is 1.51--2.17\,s faster, corresponding to an improvement of 8.0--11.0\%. Because all four methods evaluate the same candidate set, this gain is attributable solely to the selection criterion. Even Downstream-Priority, which also exploits the task DAG, is 1.51\,s slower, indicating that task criticality must be evaluated for each candidate resolution rather than assigned statically. The mission-aware evaluation incurs only a small computational overhead, increasing computation time by 0.02--0.15\,s per mission, while increasing travel by at most 4\%. Reroute-Only solves just 15\% and 56\% of the missions because a blocked robot often has no feasible alternative route. Its makespan on the solved subset is therefore not directly comparable to those of the other methods.

\subsubsection{Downstream Criticality and Component Ablation}
\label{sec:criticality}

\begin{table}[!t]
\centering
\caption{Fixed two-robot bottleneck with varying downstream duration (top) and component ablation on controlled missions (bottom).}
\label{tab:criticality}
\footnotesize
\setlength{\tabcolsep}{2pt}
\renewcommand{\arraystretch}{1.1}
\begin{tabular*}{\columnwidth}{@{\extracolsep{\fill}}ccccccc}
\toprule
 & \multicolumn{2}{c}{First robot} & \multicolumn{2}{c}{Makespan (s)$\downarrow$} & & \\
\cmidrule(lr){2-3}\cmidrule(lr){4-5}
$\Delta\Lambda^{\mathrm{down}}$ (s) & MARCO & Local & MARCO & Local & $\Delta T$ (s)$\uparrow$ & Reduction (\%)$\uparrow$ \\
\midrule
$-8$ & $\bm{R_2}$ & $R_1$ & \textbf{15.13} & 17.48 & \textbf{2.35} & \textbf{13.4} \\
$-4$ & $\bm{R_2}$ & $R_1$ & \textbf{11.13} & 13.48 & \textbf{2.35} & \textbf{17.4} \\
$0$  & $R_1$ & $R_1$ & 9.48  & 9.48  & 0.00 & 0.0 \\
$4$  & $R_1$ & $R_1$ & 11.13 & 11.13 & 0.00 & 0.0 \\
$8$  & $R_1$ & $R_1$ & 15.13 & 15.13 & 0.00 & 0.0 \\
\bottomrule
\end{tabular*}
\vspace{4pt}

\begin{tabular*}{\columnwidth}{@{\extracolsep{\fill}}lccc}
\toprule
Method & Makespan (s)$\downarrow$ & Comp.\ time (s)$\downarrow$ & $\Delta T$ (s) \\
\midrule
Full MARCO & \textbf{17.47} & 0.316 & -- \\
w/o future prediction & 18.29 & 0.726 & 0.82 \\
w/o composed clearance & 17.97 & 0.197 & 0.27 \\
\bottomrule
\end{tabular*}
\end{table}

To isolate the role of downstream dependencies, we consider a fixed two-robot bottleneck and vary only the downstream task durations. The geometry, start positions, goals, feasible interventions, and local motion costs remain unchanged. Let $\Lambda_R^{\mathrm{down}}$ denote the remaining downstream critical-path duration of robot $R$, and define $\Delta\Lambda^{\mathrm{down}} = \Lambda_{R_1}^{\mathrm{down}} - \Lambda_{R_2}^{\mathrm{down}} \in\{-8,-4,0,4,8\}\,\mathrm{s}$ (Table~\ref{tab:criticality}, top). The local policies always let $R_1$ pass first, whereas MARCO prioritizes the robot on the downstream critical path. The two decisions coincide when $\Delta\Lambda^{\mathrm{down}}\ge0$. When $\Delta\Lambda^{\mathrm{down}}<0$, MARCO instead lets $R_2$ pass first, reducing the makespan by 2.35\,s, corresponding to improvements of 13.4\% and 17.4\% at $-8$\,s and $-4$\,s, respectively. This reduction equals the waiting time imposed on the critical robot by the local order, consistent with Corollary~\ref{cor:order}, and matches the gap $(g-1)p$ of Proposition~\ref{prop:local_gap} for $g=2$.

Table~\ref{tab:criticality} (bottom) ablates two additional components on the controlled dataset, complementing the criterion ablation of Table~\ref{tab:intervention_ablation}. Removing future spatial prediction, which orients the new pairs $\mathcal{P}^{\mathrm{new}}(u_k)$ on the reservation table (Section~\ref{subsec:maxplus_evaluation}), preserves a 100\% success rate but increases the makespan by 0.82\,s (4.5\%) and the computation time to 0.726\,s. This suggests that candidates are then evaluated without accounting for the conflicts they create. Removing composed clearance has the opposite effect. The success rate drops to 70\%, while the makespan of the solved missions increases by only 0.27\,s. Thus, composed clearance primarily determines \emph{whether} a conflict can be resolved, whereas future spatial prediction determines \emph{how effectively} it is resolved.

\subsection{Computational Scalability}
\label{subsec:scalability_eval}
\begin{figure}[t]
    \centering
    \includegraphics[width=\columnwidth]{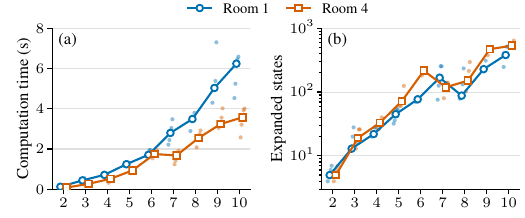}
    \caption{Conflict-group scalability for 2--10 robots: (a) computation time and (b) expanded search states. Lines show the median and dots the individual trials.}
    \label{fig:conflict_scalability}
\end{figure}

\begin{figure}[t]
    \centering
    \includegraphics[width=\columnwidth]{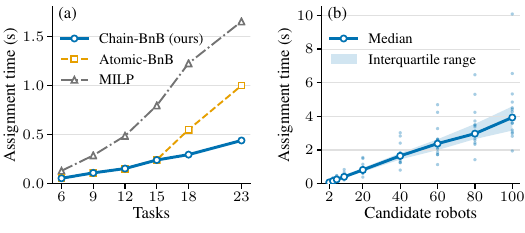}
    \caption{Assignment computation time. (a) Mean versus the number of tasks, with four robots. (b) Chain-BnB with 2--100 candidate robots and DAGs of 4--9 tasks on the MovingAI warehouse map, with the median, interquartile range, and 16 workloads per size.}
    \label{fig:assignment_runtime}
\end{figure}

\begin{figure}[!t]
    \centering
    \includegraphics[width=\linewidth]{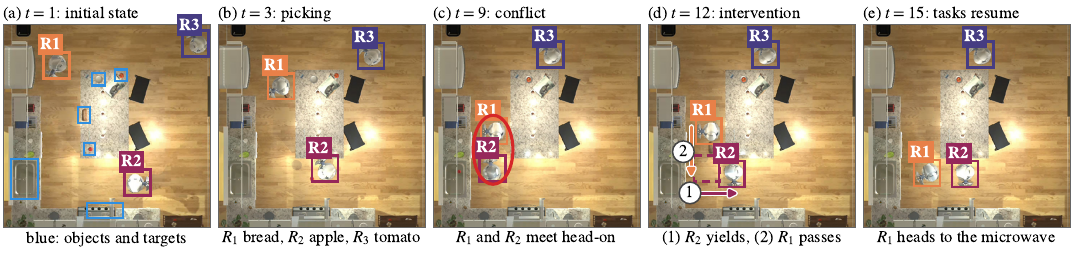}
    \caption{Household mission in AI2-THOR. Blue marks targets, the red ellipse the conflict, dashed boxes previous positions, and circled numbers the execution order.}
    \label{fig:ai2thor_execution}
\end{figure}

The first experiment stress-tests a single MDGS invocation. Conflict groups of 2--10 robots are generated in Room~1 and Room~4, with five trials for each room and group size (Fig.~\ref{fig:conflict_scalability}). Groups of 2--4 robots are resolved in a median of less than 0.8\,s, while groups of ten require 6.24\,s and 3.58\,s, respectively. This increase is expected because each additional robot introduces new priority hypotheses and expands the search space (Lemma~\ref{lem:branches}). These large groups represent a worst case, since conflicts in the mission benchmarks typically involve far fewer robots.

The second experiment evaluates the scalability of the offline assignment stage (Fig.~\ref{fig:assignment_runtime}). In Fig.~\ref{fig:assignment_runtime}(a), Chain-BnB is compared with Atomic-BnB, which performs the same search over individual tasks, and with an equivalent mixed-integer linear program (MILP) solved by Gurobi~\cite{gurobi2026}. With four robots and up to 23 tasks, Chain-BnB requires 0.44\,s at the largest problem size, compared with 1.0\,s for Atomic-BnB and 1.65\,s for the MILP. The speedup stems from searching over chains in $\Theta_{\mathrm{chain}}$ rather than individual tasks in $\Theta_{\mathrm{topo}}$. In Fig.~\ref{fig:assignment_runtime}(b), the number of candidate robots varies from 2 to 100 for 16 fixed task DAGs containing 4--9 tasks on the MovingAI warehouse map~\cite{sturtevant2012benchmarks}. All 144 instances are solved successfully, and the median runtime increases from 0.077\,s to 3.93\,s across the tested range.
\subsection{End-to-End Validation in AI2-THOR and on Real Robots}
\label{subsec:demo}

We validate the complete pipeline on a household mission in AI2-THOR (Fig.~\ref{fig:ai2thor_execution}). An LLM-based front end, which is not evaluated here, translates the instruction into a task DAG with three parallel branches, and Chain-BnB assigns one branch to each robot. At $t=9$\,s, $R_1$ and $R_2$ encounter each other beside the kitchen island. MARCO moves $R_2$ aside, allowing $R_1$, which lies on the longer remaining critical path, to pass first.

\begin{figure}[t]
    \centering
    \includegraphics[width=0.92\columnwidth]{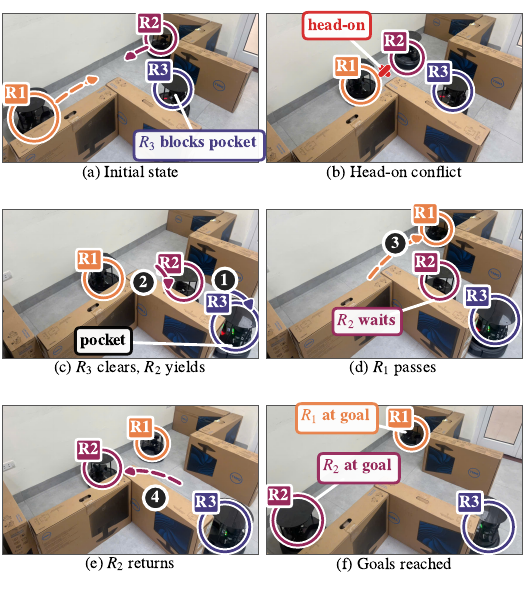}
    \caption{Real-world execution: $R_3$ clears the pocket, $R_2$ yields inside it, and $R_1$ passes before $R_2$ continues.}
    \label{fig:real_world_execution}
\end{figure}

We further evaluate MARCO on three TurtleBot~4 robots running ROS~2 Humble in a T-junction environment with 0.8\,m-wide corridors, too narrow for two robots to pass simultaneously. Robots $R_1$ and $R_2$ have opposing goals, while $R_3$ occupies the side pocket. A laptop runs MARCO, adaptive Monte Carlo localization, and Nav2 for all robots, and Nav2 tracks the A$^*$ paths of the selected branch at 0.14\,m/s. MARCO successfully completes 9 of 10 trials, with a median planning time of 0.21\,s per conflict. The remaining trial fails because localization drift causes one robot to lose its pose estimate in a narrow corridor. In the execution shown in Fig.~\ref{fig:real_world_execution}, $R_3$ first moves deeper into the pocket, $R_2$ yields there, and $R_1$ passes through, matching branch $u_2$ of Fig.~\ref{fig:execgraph}(c). The events occur in the predicted order, but the realized completion time is 37.04\,s rather than the predicted 26.35\,s (Table~\ref{tab:real_prediction}), reflecting the mismatch between the holonomic motion model used for prediction and the stop-and-turn behavior of the differential-drive robots.

\begin{table}[h]
\centering
\caption{Predicted and observed event times in the trial of Fig.~\ref{fig:real_world_execution}.}
\label{tab:real_prediction}
\footnotesize
\setlength{\tabcolsep}{2pt}
\renewcommand{\arraystretch}{1.1}
\begin{tabular*}{\columnwidth}{@{\extracolsep{\fill}}lccc}
\toprule
Event & Predicted (s) & Observed (s) & Lag (s) \\
\midrule
Contact trigger    & 2.40  & 3.24  & 0.84 \\
$R_3$ clearance    & 5.75  & 7.24  & 1.49 \\
$R_2$ yielding     & 11.65 & 17.00 & 5.35 \\
$R_2$ resumes      & 12.75 & 17.40 & 4.65 \\
Mission completion & 26.35 & 37.04 & 10.69 \\
\bottomrule
\end{tabular*}
\end{table}

\subsection{Limitations}
\label{subsec:limitations}
MARCO has several limitations. The score $\hat T$ is computed from the nominal durations of Assumption~\ref{as:nominal}; consequently, it predicts relative branch quality more reliably than absolute completion times. In the real-robot experiments, the realized completion time exceeded the prediction by 10.69\,s (Table~\ref{tab:real_prediction}), although the order of conflict events remained unchanged. Because of restrictions (S1)--(S3), $\hat T$ is a prediction rather than a bound. As a result, MARCO does not guarantee optimality for Problem~\ref{prob:ideal}, and liveness is not guaranteed: the bounded search may fail to find a realizable branch, and repeated conflict resolutions are not proven free of livelock. Theorem~\ref{thm:safety} establishes safety only for a single committed conflict event without early releases; safety beyond this setting relies on the per-step guard. The online search scales with the number of priority hypotheses. In our experiments, one MDGS invocation required a median of up to 6.24\,s for conflict groups containing ten robots. Finally, Chain-BnB is exact only over $\Theta_{\mathrm{chain}}$, ignores future motion conflicts during assignment, and keeps the task assignment fixed throughout execution.

\section{Conclusion}
\label{sec:conclusion}
This paper presented MARCO, a two-level framework that combines dependency-aware task assignment with mission-aware runtime coordination through a disjunctive execution graph. By coupling robot motion with the remaining task DAG, the graph enables the cost of a conflict resolution to be evaluated through its impact on the remaining mission makespan. MDGS exploits this representation to compare alternative resolutions, ranging from waiting and rerouting to composed clearances, and executes the branch with the smallest predicted makespan. In simulation, MARCO successfully solved all benchmark missions, whereas no external baseline did, and consistently shortened mission completion times relative to local selection rules operating on the same candidate set. Future work will improve duration prediction, accelerate search for large conflict groups, incorporate online task reassignment, and evaluate MARCO on larger heterogeneous fleets of real robots.
\bibliographystyle{IEEEtran}
\bibliography{ref}

@INPROCEEDINGS{Pinkam2016,
  author={Pinkam, Nantawat and Bonnet, François and Chong, Nak Young},
  booktitle={2016 16th International Conference on Control, Automation and Systems (ICCAS)}, 
  title={Robot collaboration in warehouse}, 
  year={2016},
  volume={},
  number={},
  pages={269-272},
  doi={10.1109/ICCAS.2016.7832331}}

@article{gerkey2004formal,
  author  = {Brian P. Gerkey and Maja J. Matari{\'c}},
  title   = {A Formal Analysis and Taxonomy of Task Allocation in Multi-Robot Systems},
  journal = {The International Journal of Robotics Research},
  volume  = {23},
  number  = {9},
  pages   = {939--954},
  year    = {2004},
  doi     = {10.1177/0278364904045564}
}

@article{keskin2024decentralized,
  author  = {Keskin, M. Onur and Cant{\"u}rk, Furkan and Eran, Cihan and Aydo{\u{g}}an, Reyhan},
  title   = {Decentralized multi-agent path finding framework and strategies based on automated negotiation},
  journal = {Autonomous Agents and Multi-Agent Systems},
  volume  = {38},
  number  = {1},
  pages   = {10},
  year    = {2024},
  doi     = {10.1007/s10458-024-09639-8}
}

@article{mannucci2021provably,
  author  = {Mannucci, Anna and Pallottino, Lucia and Pecora, Federico},
  title   = {On Provably Safe and Live Multirobot Coordination With Online Goal Posting},
  journal = {IEEE Transactions on Robotics},
  volume  = {37},
  number  = {6},
  pages   = {1973--1991},
  year    = {2021}
}

@inproceedings{luna2011push,
  author    = {Luna, Ryan and Bekris, Kostas E.},
  title     = {Push and Swap: Fast Cooperative Path-Finding with Completeness Guarantees},
  booktitle = {Proceedings of the 22nd International Joint Conference on Artificial Intelligence (IJCAI)},
  year      = {2011},
  pages     = {294--300}
}

@inproceedings{li2021rhcr,
  author    = {Li, Jiaoyang and Tinka, Andrew and Kiesel, Scott and Durham, Joseph W. and Kumar, T. K. Satish and Koenig, Sven},
  title     = {Lifelong Multi-Agent Path Finding in Large-Scale Warehouses},
  booktitle = {Proceedings of the AAAI Conference on Artificial Intelligence},
  volume    = {35},
  number    = {13},
  year      = {2021},
  pages     = {11272--11281}
}

@article{reveliotis2011conflict,
  author  = {Reveliotis, Spyros A. and Roszkowska, Elzbieta},
  title   = {Conflict Resolution in Free-Ranging Multivehicle Systems: A Resource Allocation Paradigm},
  journal = {IEEE Transactions on Robotics},
  volume  = {27},
  number  = {2},
  pages   = {283--296},
  year    = {2011},
  doi     = {10.1109/TRO.2010.2098270}
}

@article{okumura2022pibt,
  author  = {Okumura, Keisuke and Machida, Manao and D{\'e}fago, Xavier and Tamura, Yasumasa},
  title   = {Priority inheritance with backtracking for iterative multi-agent path finding},
  journal = {Artificial Intelligence},
  volume  = {310},
  pages   = {103752},
  year    = {2022}
}

@inproceedings{okumura2023lacam,
  author    = {Okumura, Keisuke},
  title     = {{LaCAM}: Search-Based Algorithm for Quick Multi-Agent Pathfinding},
  booktitle = {Proceedings of the AAAI Conference on Artificial Intelligence},
  volume    = {37},
  number    = {10},
  pages     = {11655--11662},
  year      = {2023}
}

@article{andreychuk2022ccbs,
  author  = {Andreychuk, Anton and Yakovlev, Konstantin and Surynek, Pavel and Atzmon, Dor and Stern, Roni},
  title   = {Multi-agent pathfinding with continuous time},
  journal = {Artificial Intelligence},
  volume  = {305},
  pages   = {103662},
  year    = {2022}
}

@article{draganjac2016decentralized,
  author  = {Draganjac, Ivica and Mikli{\'c}, Damjan and Kova{\v{c}}i{\'c}, Zdenko and Vasiljevi{\'c}, Goran and Bogdan, Stjepan},
  title   = {Decentralized Control of Multi-{AGV} Systems in Autonomous Warehousing Applications},
  journal = {IEEE Transactions on Automation Science and Engineering},
  volume  = {13},
  number  = {4},
  pages   = {1433--1447},
  year    = {2016},
  doi     = {10.1109/TASE.2016.2603781}
}

@article{mascis2002blocking,
  author  = {Mascis, Alessandro and Pacciarelli, Dario},
  title   = {Job-Shop Scheduling with Blocking and No-Wait Constraints},
  journal = {European Journal of Operational Research},
  volume  = {143},
  number  = {3},
  pages   = {498--517},
  year    = {2002},
  doi     = {10.1016/S0377-2217(01)00338-1}
}

@article{dariano2008reordering,
  author  = {D'Ariano, Andrea and Corman, Francesco and Pacciarelli, Dario and Pranzo, Marco},
  title   = {Reordering and Local Rerouting Strategies to Manage Train Traffic in Real Time},
  journal = {Transportation Science},
  volume  = {42},
  number  = {4},
  pages   = {405--419},
  year    = {2008},
  doi     = {10.1287/trsc.1080.0247}
}

@inproceedings{Bischoff2020,
  author    = {Esther Bischoff and Fabian Meyer and Jairo Inga and S{\"o}ren Hohmann},
  title     = {Multi-Robot Task Allocation and Scheduling Considering Cooperative Tasks and Precedence Constraints},
  booktitle = {2020 IEEE International Conference on Systems, Man, and Cybernetics (SMC)},
  pages     = {3949--3956},
  year      = {2020},
  publisher = {IEEE},
  doi       = {10.1109/SMC42975.2020.9283215}
}

@article{Choudhury2022,
  author  = {Shushman Choudhury and Jayesh K. Gupta and Mykel J. Kochenderfer and Dorsa Sadigh and Jeannette Bohg},
  title   = {Dynamic Multi-Robot Task Allocation under Uncertainty and Temporal Constraints},
  journal = {Autonomous Robots},
  volume  = {46},
  number  = {1},
  pages   = {231--247},
  year    = {2022},
  doi     = {10.1007/s10514-021-10022-9}
}

@inproceedings{GosrichICRA23,
  author    = {Walker Gosrich and Siddharth Mayya and Saaketh Narayan and Matthew Malencia and Saurav Agarwal and Vijay Kumar},
  title     = {Multi-Robot Coordination and Cooperation with Task Precedence Relationships},
  booktitle = {2023 IEEE International Conference on Robotics and Automation (ICRA)},
  pages     = {5800--5806},
  year      = {2023},
  publisher = {IEEE},
  doi       = {10.1109/ICRA48891.2023.10160998}
}

@article{obata2025lipllm,
  author  = {Obata, Kazuma and Aoki, Tatsuya and Horii, Takato and Taniguchi, Tadahiro and Nagai, Takayuki},
  title   = {{LiP-LLM}: Integrating Linear Programming and Dependency Graph With Large Language Models for Multi-Robot Task Planning},
  journal = {IEEE Robotics and Automation Letters},
  volume  = {10},
  number  = {2},
  pages   = {1122--1129},
  year    = {2025},
  doi     = {10.1109/LRA.2024.3518105}
}

@article{nguyen2026osdag,
  title={OSDAG: Online Scheduling for Efficient Multi-Robot Collaboration},
  author={Canh, Thanh Nguyen and Viet, Thang Tran and Van Dinh, Phuc and HoangVan, Xiem and Chong, Nak Young},
  journal={arXiv preprint arXiv:2606.15255},
  year={2026}
}

@article{qiu2025integrated,
  author  = {Qiu, Zihan and Long, Jiancheng and Yu, Yang and Chen, Shukai},
  title   = {Integrated Task Assignment and Path Planning for Multi-Type Robots in an Intelligent Warehouse System},
  journal = {Transportation Research Part E: Logistics and Transportation Review},
  volume  = {194},
  pages   = {103883},
  year    = {2025},
  doi     = {10.1016/j.tre.2024.103883}
}

@article{sharon2015cbs,
  author  = {Sharon, Guni and Stern, Roni and Felner, Ariel and Sturtevant, Nathan R.},
  title   = {Conflict-Based Search for Optimal Multi-Agent Pathfinding},
  journal = {Artificial Intelligence},
  volume  = {219},
  pages   = {40--66},
  year    = {2015},
  doi     = {10.1016/j.artint.2014.11.006}
}

@article{kedia2022pccbs,
  title   = {Optimal Multi-Agent Path Finding for Precedence Constrained Planning Tasks},
  author  = {Kedia, Kushal and Jenamani, Rajat Kumar and Hazra, Aritra and Chakrabarti, Partha Pratim},
  journal = {arXiv preprint arXiv:2202.10449},
  year    = {2022},
  doi     = {10.48550/arXiv.2202.10449}
}

@inproceedings{ZhangAAMAS22,
  author    = {Han Zhang and Jingkai Chen and Jiaoyang Li and Brian C. Williams and Sven Koenig},
  title     = {Multi-Agent Path Finding for Precedence-Constrained Goal Sequences},
  booktitle = {Proceedings of the 21st International Conference on Autonomous Agents and Multiagent Systems (AAMAS)},
  pages     = {1464--1472},
  year      = {2022}
}

@article{balas1969machine,
  author  = {Balas, Egon},
  title   = {Machine Sequencing via Disjunctive Graphs: An Implicit Enumeration Algorithm},
  journal = {Operations Research},
  volume  = {17},
  number  = {6},
  pages   = {941--957},
  year    = {1969}
}

@article{hoenig2019adg,
  author  = {H{\"o}nig, Wolfgang and Kiesel, Scott and Tinka, Andrew and Durham, Joseph W. and Ayanian, Nora},
  title   = {Persistent and Robust Execution of {MAPF} Schedules in Warehouses},
  journal = {IEEE Robotics and Automation Letters},
  volume  = {4},
  number  = {2},
  pages   = {1125--1131},
  year    = {2019}
}

@article{berndt2024receding,
  author  = {Berndt, Alexander and van Duijkeren, Niels and Palmieri, Luigi and Kleiner, Alexander and Keviczky, Tam{\'a}s},
  title   = {Receding Horizon Re-Ordering of Multi-Agent Execution Schedules},
  journal = {IEEE Transactions on Robotics},
  volume  = {40},
  pages   = {1356--1372},
  year    = {2024}
}

@inproceedings{FengICAPS24,
  author    = {Ying Feng and Adittyo Paul and Zhe Chen and Jiaoyang Li},
  title     = {A Real-Time Rescheduling Algorithm for Multi-Robot Plan Execution},
  booktitle = {Proceedings of the International Conference on Automated Planning and Scheduling (ICAPS)},
  volume    = {34},
  pages     = {201--209},
  year      = {2024},
  doi       = {10.1609/icaps.v34i1.31477}
}

@inproceedings{SuAAAI24,
  author    = {Yifan Su and Rishi Veerapaneni and Jiaoyang Li},
  title     = {Bidirectional Temporal Plan Graph: Enabling Switchable Passing Orders for More Efficient Multi-Agent Path Finding Plan Execution},
  booktitle = {Proceedings of the AAAI Conference on Artificial Intelligence},
  volume    = {38},
  number    = {16},
  pages     = {17559--17566},
  year      = {2024},
  doi       = {10.1609/aaai.v38i16.29706}
}

@inproceedings{pecora2018loosely,
  author    = {Pecora, Federico and Andreasson, Henrik and Mansouri, Masoumeh and Petkov, Vilian},
  title     = {A Loosely-Coupled Approach for Multi-Robot Coordination, Motion Planning and Control},
  booktitle = {Proceedings of the International Conference on Automated Planning and Scheduling (ICAPS)},
  volume    = {28},
  pages     = {485--493},
  year      = {2018},
  doi       = {10.1609/icaps.v28i1.13923}
}

@article{sturtevant2012benchmarks,
  author  = {Sturtevant, Nathan R.},
  title   = {Benchmarks for Grid-Based Pathfinding},
  journal = {IEEE Transactions on Computational Intelligence and AI in Games},
  volume  = {4},
  number  = {2},
  pages   = {144--148},
  year    = {2012}
}

@misc{gurobi2026,
  author = {{Gurobi Optimization, LLC}},
  title  = {{Gurobi Optimizer Reference Manual}},
  year   = {2026},
  url    = {https://www.gurobi.com}
}

@misc{parimi2026lnsprecedence,
  author       = {Parimi, Viraj and Williams, Brian},
  title        = {Large Neighborhood Search for Multi-Agent Task Assignment and Path Finding with Precedence Constraints},
  howpublished = {arXiv preprint arXiv:2603.28968},
  year         = {2026}
}

@article{yan2026winktpg,
  author  = {Yan, Jingtian and Smith, Stephen F. and Li, Jiaoyang},
  title   = {{WinkTPG}: An Execution Framework for Multi-Agent Path Finding Using Temporal Reasoning},
  journal = {IEEE Transactions on Automation Science and Engineering},
  volume  = {23},
  pages   = {9162--9175},
  year    = {2026},
  doi     = {10.1109/TASE.2026.3688563}
}

@article{chung2026executable,
  author  = {Chung, Changhyun and Jang, Young Jae},
  title   = {Executable Multi-Agent Path Finding With Practical Hardware Constraints},
  journal = {IEEE Transactions on Automation Science and Engineering},
  volume  = {23},
  pages   = {19358--19382},
  year    = {2026},
  doi     = {10.1109/TASE.2026.3733001}
}

@article{xing2024glued,
  author  = {Xing, Zichao and Yue, Hao and Zhang, Tingqi and Wu, Weimin and Hu, Ruifen},
  title   = {Collision Avoidance and Give Way of Heterogeneous and Variable-Sized Multiple Mobile Robots Based on Glued Nodes},
  journal = {IEEE Transactions on Automation Science and Engineering},
  volume  = {21},
  number  = {3},
  pages   = {3627--3638},
  year    = {2024},
  doi     = {10.1109/TASE.2023.3282491}
}

@article{proia2026decentralized,
  author  = {Proia, Silvia and Cavone, Graziana and Calefati, Marino and Mazzoccoli, Luigi and Carli, Raffaele and Dotoli, Mariagrazia},
  title   = {Decentralized Path Planning With Supervisory Coordination for Multi-{AGV} Systems in Non-Standardized Automated Warehouses},
  journal = {IEEE Transactions on Automation Science and Engineering},
  volume  = {23},
  pages   = {13929--13949},
  year    = {2026},
  doi     = {10.1109/TASE.2026.3718227}
}

\ifanonymous\else

\makeatletter\def\@textbottom{\vskip 0pt plus 1fill}\let\@texttop\relax\makeatother
\vspace{-16pt}
\begin{IEEEbiography}[{\includegraphics[width=1in,height=1.25in,clip,keepaspectratio]{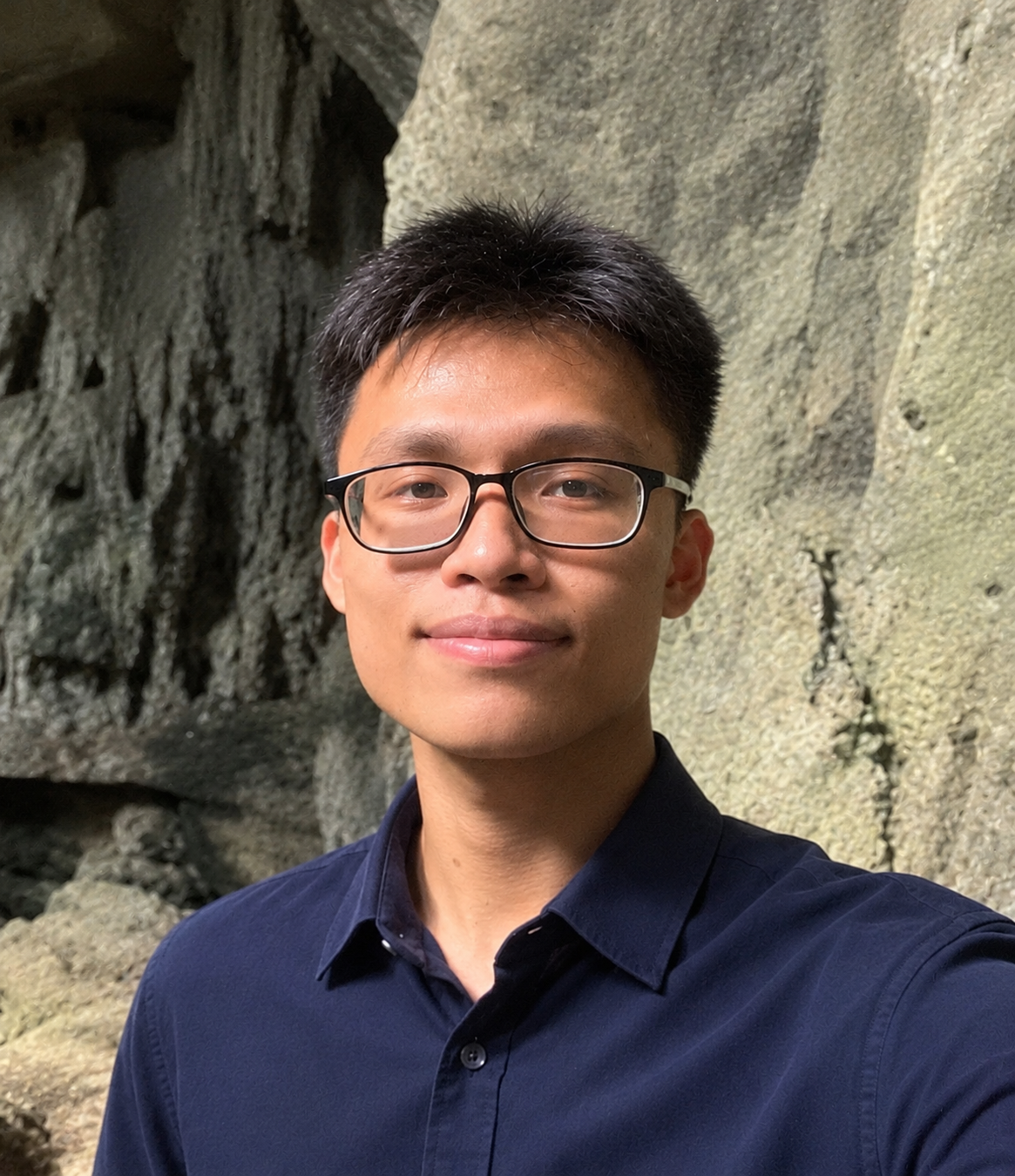}}]{Thang Tran Viet}
is currently a fourth-year undergraduate student at the University of Engineering and Technology, Vietnam National University, Hanoi, Vietnam. He has first-authored or co-authored five papers at robotics international conferences. His research interests include multi-robot systems (MRS) and human-robot interaction (HRI).
\end{IEEEbiography}
\vspace{-33pt}
\begin{IEEEbiography}[{\includegraphics[width=1in,height=1.25in,clip,keepaspectratio]{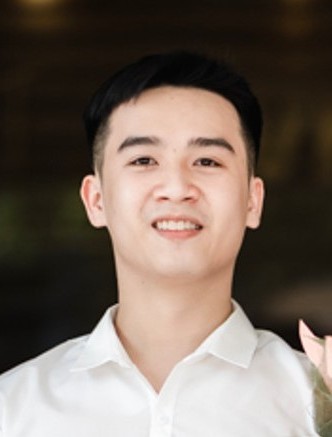}}]{Thanh Nguyen Canh}
received his Engineering Degree in Robotics Engineering at the University of Engineering and Technology, Viet Nam National University (VNU) in 2022, and his M.Sc. degree from Japan Advanced Institute of Science and Technology (JAIST), Japan in 2024. Currently, he is pursuing a Ph.D. degree at JAIST. He served as a student representative for the TC IEEE-RAS committee on Autonomous Ground Vehicles and Intelligent Transportation Systems. He was a Visiting Researcher with the University of Genoa, Genoa, Italy. He has received several technical awards for his contributions to robotics and intelligent systems, including 2 Best Paper awards at REC-ECIT 2022 and IEEE-RIVE 2023. His research interests include Robotics, SLAM, AI, and robot vision.
\end{IEEEbiography}
\vspace{-33pt}
\begin{IEEEbiography}[{\includegraphics[width=1in,height=1.25in,clip,keepaspectratio]{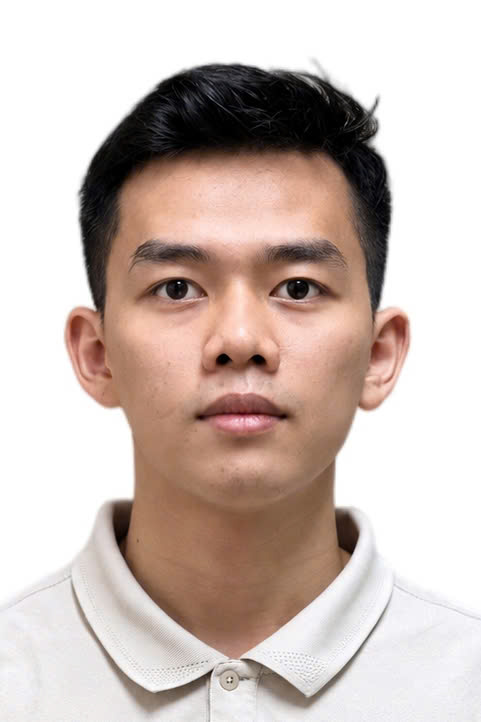}}]{Duc Manh Do}
received his B.Eng. degree in Robotics Engineering from the University of Engineering and Technology, Vietnam National University, Hanoi, Vietnam, in 2025. He is currently pursuing a master's degree at Vietnam National University. His research interests include robotics and SLAM.
\end{IEEEbiography}
\vspace{-33pt}
\begin{IEEEbiography}[{\includegraphics[width=1in,height=1.25in,clip,keepaspectratio]{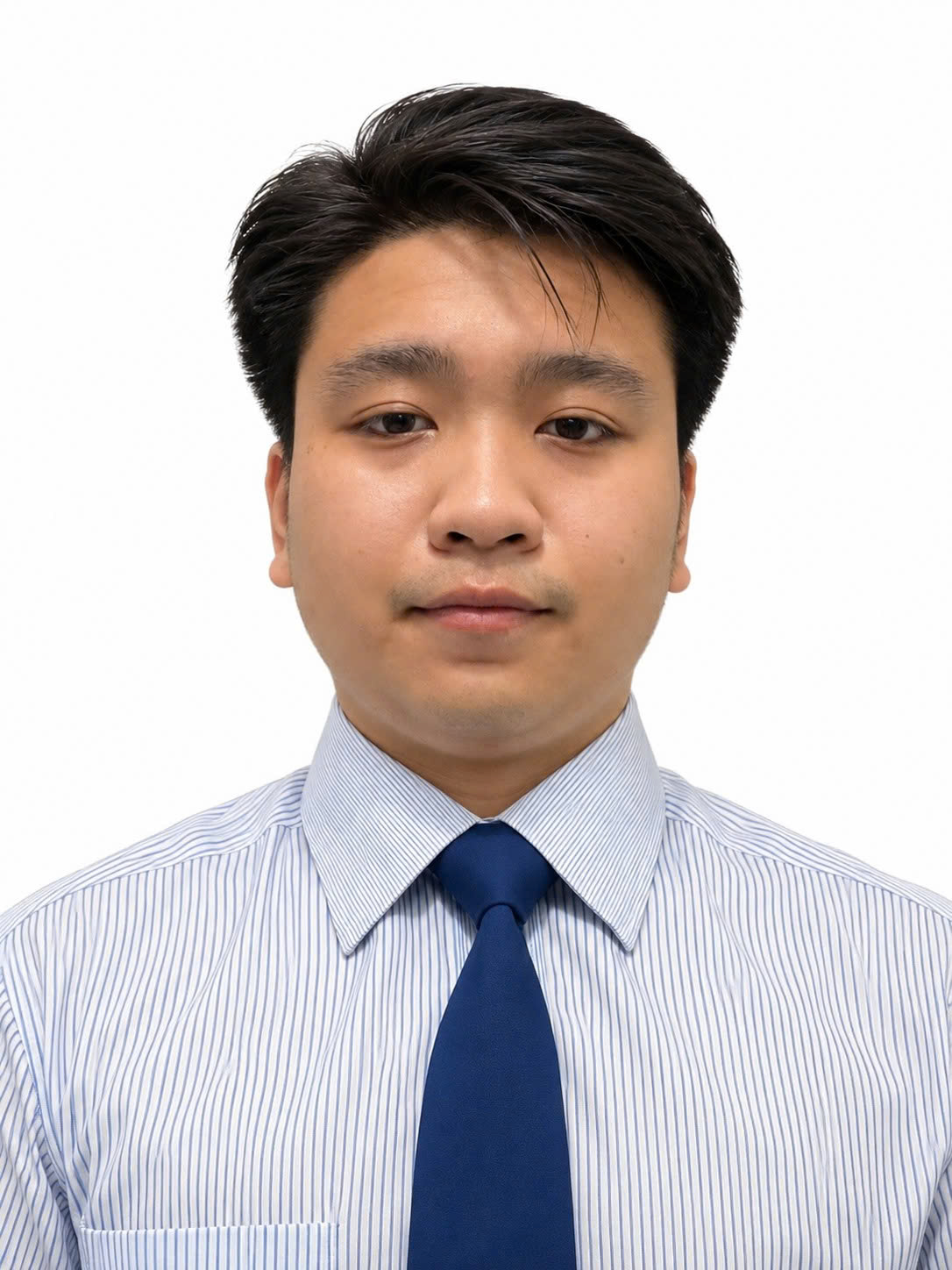}}]{Phuc Dinh Van}
is currently a fourth-year undergraduate student at the University of Engineering and Technology, Vietnam National University, Hanoi, Vietnam. His research interests include computer vision, simultaneous localization and mapping (SLAM), and robot navigation.
\end{IEEEbiography}
\vspace{-33pt}
\begin{IEEEbiography}[{\includegraphics[width=1in,height=1.25in,clip,keepaspectratio]{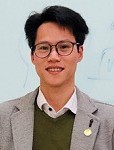}}]{Xiem HoangVan}
is an Associate Professor at the Faculty of Electronics and Telecommunications, VNU-University of Engineering and Technology, Vietnam. He received his Ph.D. degree from Lisbon University, Portugal, in 2015, his M.Sc. degree from Sungkyunkwan University, South Korea, in 2011, all in Electrical and Computer Engineering.  His research interests are machine learning, image, and video communications. Prof. Xiem has published about 100 papers on robotics, image, and video processing and regularly reviews for many renowned IEEE, IET, and EURASIP journals and serves as a technical committee member for international conferences and funding agencies worldwide. He has received several technical awards for his contributions to image and video coding, including 5 Best Paper awards at Picture Coding Symposium 2015 (Australia), the International Workshop on Advanced Image Technology 2018 (Thailand), REC-ECIT 2022, IEEE-RIVE 2023, and ATC 2024. He is a recipient of the Fraunhofer Portugal award 2015, and  Golden Globe Award for Young Scientists (under 35 years old) in Science and Technology 2019, and the VNU Top Young Scientist Award 2019.
\end{IEEEbiography}
\vspace{-33pt}
\begin{IEEEbiography}[{\includegraphics[width=1in,height=1.25in,clip,keepaspectratio]{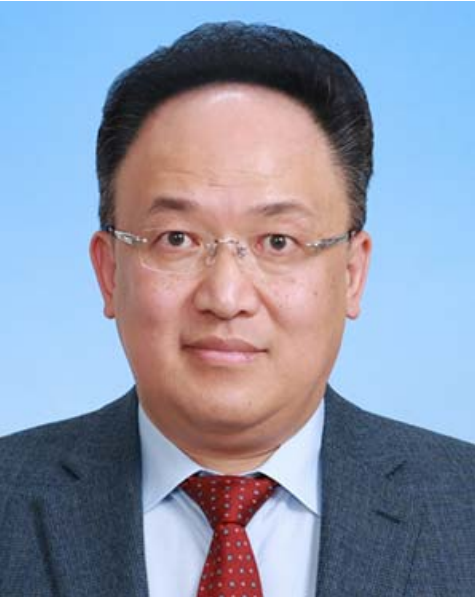}}]{Nak Young Chong} received the B.S., M.S., and Ph.D. degrees in mechanical engineering from Hanyang University, Seoul, Korea, in 1987, 1989, and 1994, respectively. From 1994 to 2003, he was with Daewoo Heavy Industries, Geoje,  Korea; Korea Institute of Science and Technology, Seoul, Korea; and Mechanical Engineering Laboratory and National Institute of Advanced Industrial Science and Technology, Tsukuba, Japan. In 2003, he joined a Faculty Member at Japan Advanced Institute of Science and Technology, Ishikawa, Japan, where he served as a Councilor, Director of the Center for Intelligent Robotics, and the Chair Professor of Intelligent Robotics Group, and is currently a Professor of information science. He was a Visiting Scholar with Northwestern University, Evanston, IL, USA; Georgia Institute of Technology, GA, USA; University of Genoa, Genoa, Italy; and Carnegie Mellon University, Pittsburgh, PA, USA, and serves/served as an Associate Faculty with the University of Nevada, Las Vegas, NV, USA; Kyung Hee University, Yongin, Korea; and Hanyang University, Ansan, Korea. He served as the Program (Co)-chair for JCK Robotics 2009, ICAM 2010, IEEE Ro-Man 2011/2013/2022, IEEE CASE 2012, URAI 2013/2014, DARS 2014, ICCAS 2016, and IEEE ARM 2019. He was the General (Co)-chair of URAI 2017 and UR 2020. He also served as the President of Korea Robotics Society, the Co-chair for IEEE RAS Networked Robots TC, and the Fujitsu Scientific System WG. He serves/served as a Senior Editor for \textit{IEEE Robotics and Automation Letters}, \textit{Intelligent Service Robotics}, and \textit{International Journal of Advanced Robotic Systems}; and as an Associate Editor for IEEE T{\scriptsize RANSACTIONS ON} R{\scriptsize OBOTICS}. 
\end{IEEEbiography}
\fi
\end{document}